\documentclass{article} 
\usepackage{iclr2027_conference,times}

\usepackage{amsmath,amsfonts,bm}

\def\eqref#1{equation~\ref{#1}}

\def\1{\bm{1}}

\def\ru{{\textnormal{u}}}

\def\rvz{{\mathbf{z}}}

\def\vtheta{{\bm{\theta}}}

\def\vc{{\bm{c}}}

\def\ve{{\bm{e}}}

\def\vg{{\bm{g}}}
\def\vh{{\bm{h}}}

\def\vp{{\bm{p}}}
\def\vq{{\bm{q}}}
\def\vr{{\bm{r}}}

\def\vu{{\bm{u}}}
\def\vv{{\bm{v}}}

\def\vy{{\bm{y}}}

\def\mF{{\bm{F}}}
\def\mG{{\bm{G}}}
\def\mH{{\bm{H}}}
\def\mI{{\bm{I}}}

\def\mK{{\bm{K}}}

\def\mR{{\bm{R}}}

\DeclareMathAlphabet{\mathsfit}{\encodingdefault}{\sfdefault}{m}{sl}
\SetMathAlphabet{\mathsfit}{bold}{\encodingdefault}{\sfdefault}{bx}{n}

\def\gO{{\mathcal{O}}}

\usepackage{hyperref}
\usepackage{url}
\usepackage{amsmath,amssymb,amsthm,mathtools,mathrsfs}
\usepackage{wrapfig}
\usepackage{titletoc}
\usepackage{subcaption}
\usepackage[capitalize,nameinlink,noabbrev]{cleveref}

\usepackage{xcolor}
\definecolor{darkblue}{rgb}{0.0,0.0,0.7}
\definecolor{darkred}{rgb}{0.4,0,0.3}
\hypersetup{
    colorlinks=true,
    linkcolor=darkred,
    citecolor=darkblue,
    filecolor=darkblue,
    urlcolor=darkblue
}
\crefformat{equation}{#2Equation~(#1)#3}

\colorlet{revision_color}{blue}

\usepackage[normalem]{ulem}

\theoremstyle{plain} 
\newtheorem{theorem}{Theorem}[section]     
\newtheorem{lemma}[theorem]{Lemma}         
\newtheorem{proposition}[theorem]{Proposition} 
\newtheorem{corollary}[theorem]{Corollary}   

\theoremstyle{definition} 

\theoremstyle{remark} 
\newtheorem*{remark}{Remark}               

\title{Distributed Natural Policy Gradients with Poissonized Determinantal Averaging}

\author{Beining Zhang\thanks{Equal contribution.}, Zhengkai Sun\footnotemark[1], Yihe Zhou \& Mingfei Sun\thanks{Corresponding author.}  \\
Department of Computer Science\\
University of Manchester \\
Manchester, United Kingdom \\
\texttt{\{beining.zhang, yihe.zhou\}@postgrad.manchester.ac.uk} \\
\texttt{zhengkai.sun@student.manchester.ac.uk}\\
\texttt{mingfei.sun@manchester.ac.uk}
}

\iclrfinalcopy 
\begin{document}

\maketitle

\begin{abstract}
Natural Policy Gradients (NPG) can exploit the low-rank structure of the empirical Fisher via the Woodbury identity, replacing a parameter-space solve with a sample-space system. While computationally attractive, this formulation incurs $\mathcal{O}(Bd)$ memory for $B$ samples and $d$ parameters. Data parallelism can reduce this cost, but naively averaging local empirical NPG directions does not recover the pooled-batch estimator due to finite-sample bias from Fisher inversion and Fisher–gradient coupling. We propose Poissonized Determinantal Averaging (PDA), which extends determinantal averaging to on-policy NPG through Poissonized local sampling and determinant weights computed in sample space. PDA communicates only one parameter-sized direction and one scalar per worker. We show that, for any fixed number of workers $N$,  PDA matches the full $1/(NB)$ leading-order bias term of pooled Poissonized NPG as the expected local batch size $B$ grows, leaving an $\mathcal{O}_N(B^{-2})$ gap in expectation, whereas uniform averaging retains the local $1/B$ bias. Consistent with prior results on determinantal averaging, PDA also converges to the population damped NPG direction as $N\to\infty$ for fixed $B$. Across eight MuJoCo and Procgen tasks, PDA more closely matches pooled NPG than uniform averaging while retaining favorable compute and memory scaling.

\end{abstract}

\section{Introduction}
\label{sec:introduction}

Natural Policy Gradients (NPG)~\citep{npg} precondition the policy gradient with the inverse Fisher information matrix, yielding the direction of steepest local policy improvement under the KL-divergence geometry. Both the Fisher matrix and the policy gradient are population expectations under the policy-induced state-action distribution and are usually estimated from finite on-policy samples, giving rise to an empirical NPG update.
Crucially, the empirical Fisher has a low-rank structure. 
Given $B$ samples and $d$ policy parameters, it is a $d\times d$ matrix formed from a sum of $B$ rank-one score outer products, and therefore has rank at most $B$. 
This structure can be exploited through the Woodbury matrix identity. 
For a damped empirical Fisher, Woodbury transforms the $d\times d$ parameter-space linear system required by NPG into an equivalent $B\times B$ system in sample space, making the computation substantially more tractable when $B\ll d$. 
Such sample-space formulations have been widely studied for natural-gradient methods in supervised learning~\citep{amari2000adaptive, roux2007topmoumoute, wu2024improvedEF, guzman2026improving} and have recently attracted increasing interest in reinforcement learning~\citep{rat}.

A key limitation of Woodbury-based methods for large-scale policy optimization is their memory footprint. In general, they require \(\gO(Bd)\) memory to store per-sample score vectors and \(\gO(B^2)\) memory for the corresponding sample-space Gram matrix. In the practically relevant regime \(B\ll d\), the dominant memory cost is therefore typically \(\gO(Bd)\).
A natural approach to reducing this cost is data-parallel distributed optimization, such as centralized SGD (CSGD), as commonly used in large-scale first-order training \citep{csgd_theoretical,csgd_practical}. 
Under synchronous data parallelism, $N$ workers evaluate gradients at the same shared parameters using disjoint local mini-batches of size $B$, 
after which the local gradients are uniformly averaged to produce the global update. 
For an additive empirical objective, this procedure is exactly equivalent to computing a single gradient over the pooled batch of $NB$ samples, while distributing its computation and memory across the $N$ workers.
Applying the same principle to Woodbury-based NPG is particularly appealing. 
Relative to processing the pooled $NB$-sample batch on a single worker, each worker only needs to store $B$ score vectors, reducing the dominant per-worker memory cost from $\gO(NBd)$ to $\gO(Bd)$, i.e., by a factor of $N$. Moreover, operations involving the sample-space Gram matrix are performed on a $B\times B$ matrix rather than an $NB\times NB$ matrix, yielding up to a quadratic reduction in the corresponding per-worker Gram construction cost.

Unlike CSGD, however, uniformly averaging local empirical NPG directions does not recover the NPG update computed from the pooled batch. The key difficulty is that empirical NPG is a nonlinear function of its sampled quantities. In particular, the inverse of an empirical Fisher matrix is generally biased,
and, in standard on-policy implementations, the empirical Fisher and policy gradient are typically estimated from the same samples, introducing additional dependence between curvature and gradient. 
Together, these effects induce a finite-sample bias in the empirical NPG direction.
This bias matters for data parallelism. Uniformly averaging the local directions as in CSGD reduces their variance by a factor of $N$ but leaves their bias at the single-worker level, whereas the bias of the pooled estimator computed from the same $NB$ samples decreases as $1/(NB)$ (\cref{sec:theoretic-results}). Unlike zero-mean noise, this bias does not cancel in the first-order effect of an update on the return, and can systematically deflect the updates from the natural gradient direction (\cref{app:bias-variance-return}). Empirically, uniform averaging improves on a single worker in only a few tasks despite its lower variance (\cref{fig:det_plain_performance}). Matching the pooled estimator's bias instead lets additional workers act like a larger batch in expectation (\cref{app:pooled-gap}). This motivates reducing the bias of uniform averaging.

A natural candidate for correcting this discrepancy is determinantal averaging (DA)~\citep{derezinski2019distributed}, which compensates for the bias introduced by inverting random local curvature estimates in distributed Newton methods. 
Extending DA to empirical NPG further requires handling both policy-induced random Fisher atoms and Fisher-gradient coupling. Separately, \citet{double_descent} establish useful determinant expectation identities for Poisson random designs, providing important algebraic machinery for extending determinant weighting to our setting.

Building on these ideas, we introduce \emph{Poissonized Determinantal Averaging} (PDA). 
Each worker draws a Poisson-distributed number of $\textnormal{K}_i$ on-policy samples and computes its local empirical NPG direction in sample space via the Woodbury identity, solving a $K_i\times K_i$ system instead of a $d\times d$ one. By Sylvester's determinant identity, the same factorization also yields the worker's determinant weight, so neither the Fisher nor its determinant is ever formed in parameter space. The resulting directions are aggregated using normalized determinant weights. 
We show that PDA matches the pooled large-batch NPG estimator to leading order in expectation, while requiring only vector-level communication.

Our contributions are summarized as follows:
\begin{itemize}
\item We introduce Poissonized Determinantal Averaging (PDA), a data-parallel method that extends determinantal averaging to on-policy empirical NPG with neural-network policies. Each worker draws Poisson minibatch counts during on-policy collection, obtains both its local direction and its determinant weight from a single sample-space factorization, and communicates only one parameter-sized vector and one scalar per update.

\item We characterize the finite-sample bias of empirical NPG under Poisson sampling, identifying a leading coefficient with an inversion component and a Fisher--gradient coupling component.
We show that uniform averaging retains the single-worker bias for every number of workers $N$, whereas PDA recovers the full $\gO((NB)^{-1})$ leading bias of pooled Poissonized NPG as $B\to\infty$.

\item Across eight MuJoCo and Procgen tasks, PDA more closely matches pooled NPG than uniform averaging and improves consistently with more workers. We further characterize its bias-variance tradeoff and the accuracy of the leading-order bias in the $d \gg B$ regime, and validate its predicted compute and memory scaling.
\end{itemize}

\section{Related Work}
\label{sec:related-work}
\paragraph{Sample-space empirical NPG.}
Woodbury-based methods exploit the low-rank structure of the empirical Fisher to compute the natural-gradient direction in sample space~\citep{amari2000adaptive}. This formulation has been studied extensively in supervised learning~\citep{amari2000adaptive, roux2007topmoumoute, wu2024improvedEF} and has recently gained interest in RL~\citep{rank1fisher, rat}. Constructing and factorizing the resulting $B\times B$ Gram matrix requires $\gO(B^2d+B^3)$ time and $\gO(Bd+B^2)$ memory~\citep{wu2024improvedEF}. 
Other approaches avoid explicit Fisher factorization altogether. Matrix-free methods, such as TRPO~\citep{trpo}, approximate the NPG direction using Fisher-vector products and iterative conjugate-gradient solves, while structured curvature methods such as K-FAC~\citep{pmlr-v37-martens15} rely on block-diagonal and Kronecker-factored approximations. These approaches can also be distributed~\citep{zhang2015disco, jahani2020efficientDANCE, haider2021distributed, ba2017distributed, ACKTR}, but their dominant costs arise from iterative solver steps or layerwise curvature factors rather than explicit $B\times B$ sample-space systems. They therefore address a different computational regime from the sample-space bottleneck studied here.

\paragraph{Distributed natural gradient methods.} 
Existing distributed natural-gradient methods in both supervised learning and RL rarely address the inverse Jensen gap induced by averaging local empirical Fisher inverses; instead, they typically avoid or ignore it. In supervised learning, SENG~\citep{yang2022sketch} assumes that the Woodbury sample-space Gram matrix is block diagonal across workers, enabling direct uniform averaging of local directions. By contrast, \citet{mu2022hylo} avoids the inversion gap by aggregating curvature matrices before inversion, thereby recovering the pooled direction exactly but requiring matrix, rather than vector, communication.
In RL, FedNPG~\citep{yang2024federated} considers tabular softmax policies, for which the natural-gradient direction reduces to the corresponding \(Q\)-function and no explicit Fisher inversion is required. MDNPG~\citep{chen2024decentralized} studies decentralized NPG for cooperative multi-agent RL using gradient tracking and averaging of local updates and parameters, but does not explicitly correct the bias arising from local Fisher inversion.
The closest method to ours is FedNPG-ADMM~\citep{lan2023improved}, which targets the pooled undamped empirical NPG direction in a federated setting while communicating only vectors. 
For a fixed empirical system, multiple ADMM rounds can recover the pooled solution under suitable conditions. In policy optimization, however, the empirical system changes after each policy update, while its algorithm performs only one ADMM round per update. Therefore, it tracks, rather than directly reconstructs, the current pooled NPG direction.

\paragraph{Fisher/Hessian inversion bias.}
A closely related problem, Hessian inversion bias in distributed second-order optimization, has been studied more extensively. Surrogate sketching~\citep{derezinski2020debiasing} uses data-dependent non-i.i.d. sampling together with a population-dependent regularization correction. LESS~\citep{derezinski2021sparse} requires sketch sizes exceeding the parameter dimension and leverage scores computed from the full dataset, while Newton-LESS~\citep{derezinski2021newton} relaxes this requirement to the effective dimension of the population Hessian. Optimal shrinkage~\citep{zhang2023optimal} similarly depends on population-level spectral quantities such as the effective rank. Moreover, these methods typically assume a shared population gradient rather than a stochastic gradient estimated jointly with the curvature. These assumptions are not available in our setting.
Determinantal averaging (DA)~\citep{derezinski2019distributed} is more closely related, as it requires neither $B>d$, population-dependent correction factors, nor specialized data-dependent sampling. 
Nevertheless, its distributed Newton application considers local Hessians obtained by subsampling a fixed finite dataset, applies local inverse Hessians to a shared full-data gradient, and is evaluated on linear models whose determinants are computed in parameter space. By contrast, in on-policy NPG, samples are drawn from a policy-induced distribution rather than a fixed dataset, and each worker estimates its gradient from the same samples as its Fisher. Moreover, at neural-network scale the determinants cannot be computed in parameter space.
Outside distributed second-order optimization, \citet{double_descent} develop determinant-preserving identities for Poisson random designs with jointly sampled feature--response pairs. The determinant and adjugate identities used in PDA, including the determinant-weighted identity for directions whose Fisher and gradient share samples, specialize or follow from their results (\cref{app:det-identity}). However, their focus is surrogate regression rather than distributed NPG and its bias. Neither work analyzes the Fisher--gradient coupling component of the bias or compares a distributed estimator with the pooled estimator at a finite number of workers, which is the focus of our analysis.

\section{Preliminaries}
\paragraph{Notations.} We consider a Markov decision process \(\mathcal M=(\mathcal S,\mathcal A,\mathcal P, r,\rho_0)\), where \(\mathcal S\) and \(\mathcal A\) are the state and action spaces, \(\mathcal P(s'\mid s,a)\) is the transition kernel, \(r:\mathcal S\times\mathcal A\rightarrow\mathbb R\) is the immediate reward, and \(\rho_0\) is the initial-state distribution. Parameterized by $\vtheta \in \mathbb R^d$, the policy \(\pi_\vtheta(a\mid s)\) induces trajectories through \(\textnormal{S}_0\sim\rho_0\), \(\textnormal{A}_t\sim\pi_\vtheta(\cdot\mid \textnormal{S}_t)\), and \(\textnormal{S}_{t+1}\sim\mathcal P(\cdot\mid \textnormal{S}_t,\textnormal{A}_t)\). Let \(R_t:=\sum_{k=0}^{\infty}\gamma^k r(\textnormal{S}_{t+k},\textnormal{A}_{t+k})\) denote the discounted return, where $\gamma \in [0,1)$. The action-value, state-value, and advantage functions are \(Q^{\pi_\vtheta}(s,a):=\mathbb E[R_t\mid \textnormal{S}_t=s,\textnormal{A}_t=a]\), \(V^{\pi_\vtheta}(s):=\mathbb E[R_t\mid \textnormal{S}_t=s]\), and \(A^{\pi_\vtheta}(s,a):=Q^{\pi_\vtheta}(s,a)-V^{\pi_\vtheta}(s)\), respectively, and the objective is \(J(\vtheta):=\mathbb E[R_0]\).

\paragraph{Natural Policy Gradients.}
We define NPG for a potentially continuous state--action space scenario. Let $(\mathcal X,\mathscr X,\nu_\vtheta)$ be the measurable state--action probability space induced by $\pi_\vtheta$, where $\mathcal X=\mathcal S \times \mathcal A$ is the state--action space, $\mathscr X$ is the sigma algebra on $\mathcal X$, and $\nu_\vtheta$ is the state--action probability measure under $\pi_\vtheta$. Let the advantage function be $y(x) := A^{\pi_\vtheta}(s,a)$. The per sample score function is
$\vh(x):=\nabla_\vtheta\log\pi_\vtheta(a\mid s)\in\mathbb R^d$. 
We define the population Fisher and gradient with an integral over $\mathcal X$ to support both discrete and continuous cases,
\begin{equation}
\label{eq:population-Fisher-gradient}
\mF := \int_{\mathcal X}\vh(x)\vh(x)^\top\,\nu_\vtheta(dx), \quad
\vg
=
\int_{\mathcal X}\vh(x)y(x)\,\nu_\vtheta(dx).
\end{equation}
We treat the population damped NPG as the ground truth direction for the empirical estimators to compare against:
$\vp := (\mF+\lambda \mI)^{-1}\vg$, 
where $\lambda > 0$ is the damping parameter.

\section{Poissonized Determinantal Averaging}
\label{sec:poisson-da}
We now introduce the distributed estimator studied in this work. 
Given a distributed system of $N$ workers, instead of assigning each worker a deterministic local batch size, we
Poissonize the number of samples while preserving the same expected local
sample budget \(B\). 
Specifically, independently across workers,
\begin{equation}
    \textnormal{K}_i \sim \operatorname{Poisson}(B),
    \label{eq:Poisson-count}
\end{equation}
and, conditional on \(\textnormal{K}_i\), sample
\begin{equation}
\textnormal{X}_{i1},\ldots,\textnormal{X}_{i\textnormal{K}_i}\overset{\mathrm{iid}}{\sim}\nu_\vtheta.
\label{eq:iid-marks}
\end{equation}
Thus \(B=\mathbb{E}[\textnormal{K}_i]\), while \(\textnormal{K}_i\) is the realized local batch size.
The corresponding per worker Poissonized empirical Fisher and policy gradient are
\begin{equation}
    \widehat \mF_i
    :=
    \frac1B\sum_{r=1}^{\textnormal{K}_i}
    \vh(\textnormal{X}_{ir})\vh(\textnormal{X}_{ir})^\top,
    \qquad
    \widehat \vg_i
    :=
    \frac1B\sum_{r=1}^{\textnormal{K}_i}
    \vh(\textnormal{X}_{ir})y(\textnormal{X}_{ir}).
\label{eq:pois-Fisher-gradient}
\end{equation}
Importantly, both quantities are normalized by the Poisson intensity \(B\),
rather than by the realized count \(\textnormal{K}_i\). 
The two estimators in \cref{eq:pois-Fisher-gradient} may be formed from
the same samples.
Each worker computes the damped empirical NPG direction
\begin{equation}
    \widehat \vp_i
    :=
    (\widehat \mF_i+\lambda \mI)^{-1}
    \widehat \vg_i.
\label{eq:Pois-empirical-NPG}
\end{equation}
We associate worker \(i\) with the determinantal weight $D_i := \det(\widehat \mF_i+\lambda \mI)$ and aggregate the local directions according to
\begin{equation}
    \widehat \vp_{\mathrm{PDA},N}
    :=
    \frac{
        \sum_{i=1}^N D_i\,\widehat \vp_i
    }{
        \sum_{i=1}^N D_i
    }
    = 
    \sum_{i=1}^N \frac{D_i}{
        \sum_{i=1}^N D_i
    }\,\widehat \vp_i
\label{eq:DA-estimator}
\end{equation}
The role of Poissonization is not merely to randomize the local batch size.
As discussed in the following section, Poissonization makes the determinant identities exact, even when the Fisher and gradient share the same samples.

A practical way of estimating $\widehat \vp_i$ is leveraging the Woodbury matrix identity to formulate NPG from a potentially intractable parameter space system to a tractable sample space system (see \cref{app:sample-space} for details). Let $\mH_i:=\begin{bmatrix} \vh(\textnormal{X}_{i1})&\cdots&\vh(\textnormal{X}_{i\textnormal{K}_i}) \end{bmatrix}\in\mathbb R^{d\times \textnormal{K}_i}$, the Woodbury matrix identity yields
\begin{equation}
    \widehat \vp_i=\frac{1}{\lambda}\left[\widehat \vg_i-\frac{1}{B}\mH_i\left(\lambda \mI_{\textnormal{K}_i}+\frac{1}{B}\mH_i^\top \mH_i\right)^{-1}\mH_i^\top\widehat \vg_i\right].
    \label{woodbury-npg}
\end{equation}
The determinantal weight can be evaluated entirely in the sample space.
\begin{equation}
    D_i
    =
    \det\!\left(
        \lambda \mI_d+\frac{1}{B}\mH_i\mH_i^\top
    \right)
    =
    \lambda^{d-\textnormal{K}_i}
    \det\!\left(
        \lambda \mI_{\textnormal{K}_i}+\frac{1}{B}\mH_i^\top \mH_i
    \right).
    \label{eq:sample-space-det}
\end{equation}
Taking logarithms gives
$
\log D_i
=
d\log\lambda
+
\log\det\!\left(
    \lambda \mI_{\textnormal{K}_i}+\frac{1}{B}\mH_i^\top \mH_i
\right)
-
\textnormal{K}_i\log\lambda. 
$
Since the term $d\log\lambda$ is common to all workers, it cancels when
the determinantal weights are normalized. 
Let
\begin{equation}
    s_i
    :=
    \log\det\!\left(
        \lambda \mI_{\textnormal{K}_i}+\frac{1}{B}\mH_i^\top \mH_i
    \right)
    -
    \textnormal{K}_i\log\lambda.
    \label{eq:reduced-log-det-weight}
\end{equation}
The determinantal scores are normalized using a softmax, and the resulting weights are used to aggregate the local directions:
\begin{equation}
w_i:=\frac{\exp(s_i)}{\sum_{j=1}^N\exp(s_j)},
\qquad
\widehat \vp_{\mathrm{PDA},N}=\sum_{i=1}^N w_i\widehat \vp_i.
\label{eq:DA-estimator-practical}
\end{equation}

\section{Theoretical Analysis of Poissonized Determinantal Averaging}
\label{sec:theoretic-results}

In this section, we show how closely PDA reproduces the expected behavior of pooled empirical NPG while retaining distributed local computation. Bias provides a natural basis for this comparison: relative to the population damped NPG direction $\vp$, it captures the systematic error of each estimator, and differences in bias directly characterize the gap between their expected updates. We therefore compare local estimator $\widehat \vp_i$, pooled estimator $\widehat \vp_{\mathrm{pool}}$, uniform averaging $\widehat \vp_{\mathrm{avg},N}$, and PDA $\widehat \vp_{\mathrm{PDA},N}$ through their respective biases under the Poisson sampling model introduced in~\cref{sec:poisson-da}.

We begin by characterizing the finite-sample bias of a single-worker empirical NPG estimator under the Poisson sampling model and then use this result to analyze its distributed counterparts.
\begin{proposition}[Finite-sample bias of empirical NPG]
\label{prop:local-npg-bias}
Suppose the empirical Fisher and gradient are constructed from the same
Poisson samples as in~\cref{sec:poisson-da}. If
\begin{equation}
    \int_{\mathcal X}
    \left(
        \|\vh(x)\|^8+\|\vh(x)\|^4 |y(x)|^4
    \right)
    \nu_\vtheta(dx)
    < \infty,
    \label{eq:bias-moment-assumption}
\end{equation}
then, as $B\to\infty$,
\begin{equation}
    \operatorname{Bias}(\widehat \vp_i) = \mathbb E[\widehat \vp_i]-\vp
    =
    \frac{1}{B} \vc
    +\gO(B^{-2}),
    \label{eq:local-npg-bias}
\end{equation}
where
\begin{equation}
    \vc
    :=
    \mG
    \int_{\mathcal X}
    \vh(x)\vh(x)^\top \mG
    \left[
        \vh(x)\vh(x)^\top \vp-\vh(x)y(x)
    \right]
    \nu_\vtheta(dx).
    \label{eq:local-bias-coefficient}
\end{equation}
defines the leading bias coefficient, and $\mG:=(\mF+\lambda \mI)^{-1}$.
\end{proposition}
The proof is provided in \cref{app:local-npg-bias-proof}. \cref{prop:local-npg-bias} is an asymptotic expansion of the bias with respect to the expected Poisson batch size \(B\). Thus, when \(\vc\neq\mathbf{0}\), the term \(\vc/B\) dominates the \(\gO(B^{-2})\) remainder, and the bias has asymptotic order \(B^{-1}\).

To better understand the source of this bias, the leading term can equivalently be written as
\begin{equation}
    \frac{\vc}{B}
    =
    \mG\mathbb E[\bm{\Delta}_i\mG\bm{\Delta}_i]\vp
    -
    \mG\mathbb E[\bm{\Delta}_i\mG\bm{\delta}_i],
    \label{eq:local-bias-decomposition}
\end{equation}
where $\bm{\Delta}_i:=\widehat \mF_i-\mF$ and $\bm{\delta}_i:=\widehat \vg_i-\vg$. The first term is the inversion--curvature contribution. It arises from the nonlinear dependence of the NPG direction on the empirical Fisher and reflects the inverse Jensen gap, 
\(
\mathbb{E}[ (\widehat\mF_i+\lambda\mI)^{-1}]
    \neq
    (\mF+\lambda\mI)^{-1}.
\)
The second term arises because the empirical Fisher and policy gradient are estimated from the same samples. 
Classical determinantal averaging \citep{derezinski2019distributed} considers a random inverse applied to a fixed vector 
so there is no analogous coupling term.
In contrast, we later show that PDA accounts for both contributions in the same-sample empirical NPG setting.

Recall the distributed setting introduced in~\cref{sec:poisson-da}, in which each of the $N$ workers computes a local empirical NPG direction using an expected batch size of $B$. 
With~\cref{prop:local-npg-bias}, each local estimator has bias $\operatorname{Bias}(\widehat \vp_i)$.
Pooling from all nodes, we define the pooled empirical NPG as follows
\[
\widehat \vp_{\mathrm{pool}}
:=\left(\lambda \mI+\frac1N\sum_{i=1}^N\widehat \mF_i\right)^{-1}
\left(\frac1N\sum_{i=1}^N\widehat \vg_i\right),
\]
and it yields the following bias.
\begin{corollary}[Bias of pooled empirical NPG]
\label{cor:pooled-bias}
Suppose the conditions of~\cref{prop:local-npg-bias} hold.
The superposition of \(N\) independent Poisson processes of intensity
\(B\nu_\vtheta\) is a Poisson process of intensity \(NB\nu_\vtheta\).
Therefore, the pooled estimator is distributionally equivalent to a
single Poissonized empirical NPG estimator with expected sample size
\(NB\). Consequently, as \(NB\to\infty\),
\begin{equation}
    \operatorname{Bias}(\widehat \vp_{\mathrm{pool}}) = \mathbb E[\widehat \vp_{\mathrm{pool}}]-\vp
    =
    \frac{1}{NB}\vc
    +\gO((NB)^{-2}).
    \label{eq:pooled-bias}
\end{equation}
\end{corollary}
The proof is provided in~\cref{app:uniform-pooled-bias-proof}. The pooled estimator therefore provides a natural statistical target: 
by using the combined expected sample budget, it reduces the leading bias from $\gO(B^{-1})$ to $\gO((NB)^{-1})$. 
Our goal is therefore to match the pooled estimator leading bias while computing each local NPG direction independently.

The following corollary explains why uniform averaging, 
$\widehat \vp_{\mathrm{avg},N}
:=
\frac1N\sum_{i=1}^N \widehat \vp_i$,
despite being standard in first-order distributed optimization, does not achieve this objective.
\begin{corollary}[Uniform averaging retains the local bias]
\label{cor:uniform-bias}
Since the workers are identically distributed, $\mathbb E[\widehat \vp_{\mathrm{avg},N}]=\mathbb E[\widehat \vp_i]$. Consequently, as $B\to \infty$
\begin{equation}
    \operatorname{Bias}(\widehat \vp_{\mathrm{avg},N}) = \mathbb E[\widehat \vp_{\mathrm{avg},N}]-\vp
    =
    \frac1B\vc+\gO(B^{-2}),
    \label{eq:uniform-bias}
\end{equation}
regardless of the number of workers $N$.
\end{corollary}
See proof in~\cref{app:uniform-pooled-bias-proof}. Increasing the number of workers through uniform averaging does not change the leading bias, and hence not recovering the leading bias behavior of the pooled estimator.

In contrast, with Poissonization and determinant weighting, PDA can recover the leading-order pooled bias. Recall from \cref{eq:DA-estimator} that PDA is a ratio of empirical averages. For any fixed expected local batch size \(B\), the law of large numbers implies that, as \(N\to\infty\), this ratio converges to \(\mathbb E[D_i\widehat\vp_i]/\mathbb E[D_i]\). Let \(D:=\det(\mF+\lambda\mI)\). Under Poisson sampling, the determinant-preserving identities of \citet{double_descent} give \(\mathbb E[D_i]=D\) and \(\mathbb E[D_i\widehat\vp_i]=D\vp\), where the Fisher and gradient atoms are sampled jointly.

Poissonization makes these identities exact. 
In the determinant expansion, each order-\(k\) term contains \(B^{-k}\mathbb E[(\textnormal{K}_i)_k]\), while for \(\textnormal{K}_i\sim\operatorname{Poisson}(B)\), \(\mathbb E[(\textnormal{K}_i)_k]=B^k\), so the two cancels.
With deterministic \(\textnormal{K}_i=B\), however, \(\mathbb E[(\textnormal{K}_i)_k]=(B)_k\neq B^k\) for \(k\ge2\), so the cancellation underlying the first identity is lost. Consequently, the exact identities and resulting many-worker guarantee do not extend directly to deterministic fixed-size sampling.
Detailed derivations are in \cref{app:det-identity} and \cref{app:sampling-variants}.
Together, these identities result in $\mathbb E\!\left[D_i(\widehat \vp_i-\vp)\right]=0$, and hence PDA exactly centers the weighted local NPG error, which forms the basis of its bias analysis. 
We first characterize PDA's bias as \(B\to\infty\).
\begin{theorem}[PDA's leading-order bias matching with pooled NPG]
\label{thm:joint-da-leading-bias}
Under the same-sample Poisson construction of~\cref{sec:poisson-da} and the moment condition in \cref{eq:bias-moment-assumption}, for every fixed $N\ge1$, as $B \to \infty$, 
\begin{equation}
\operatorname{Bias}(\widehat \vp_{\mathrm{PDA},N}) = \mathbb E[\widehat \vp_{\mathrm{PDA},N}]-\vp
=
\frac{\vc}{NB}
+
\gO_N\left(B^{-2}\right).
\label{eq:da-leading-bias}
\end{equation}
Combining this expansion with
\cref{cor:pooled-bias} further gives
\begin{equation}
\mathbb E[\widehat \vp_{\mathrm{PDA},N}]
-
\mathbb E[\widehat \vp_{\mathrm{pool}}]
=
\gO_N\left( B^{-2} \right).
\label{eq:da-pooled-expectation-gap}
\end{equation}
\end{theorem}
The proof is provided in \cref{app:fixed-N-da}. Under stronger moment conditions, \cref{app:uniform-da-expansion} further sharpens the remainder to $\gO(1/(NB^2))$ uniformly over $N\ge1$.

\begin{remark}
    When $B$ is large enough for the leading order term to dominate the bias, \cref{thm:joint-da-leading-bias} implies that PDA's update approximately the matches pooled update in expectation, while each worker stores and solves a system of size $N$ times smaller locally. Therefore, adding workers reduces PDA's bias as enlarging the expected batch size by N times for a single-worker NPG does, whereas uniform averaging's bias remains the same for every $N$. In the next section, we provide empirical evidence that this bias limits performance (see also \cref{app:bias-variance-return} for a one-step analysis).
\end{remark}

We next fix $B$ and let $N\to\infty$.

\begin{corollary}[Many-worker consistency]
\label{cor:many-worker-consistency}
For any fixed $B\ge1$, suppose the worker numerator--denominator pairs
are i.i.d.\ and integrable. Then
$\widehat \vp_{\mathrm{PDA},N}
\xrightarrow[N\to\infty]{\mathrm{a.s.}}
\vp$.
Moreover,
if for some $\epsilon>0$,
$\mathbb E[
D_i|\widehat \vg_i|^{1+\epsilon}
]
<\infty$,
then
$\mathbb E[\widehat \vp_{\mathrm{PDA},N}]
\longrightarrow \vp$.
\end{corollary}
The almost sure convergence is analogous to the consistency of determinantal averaging for distributed Newton steps~\citep[Corollary~3]{derezinski2019distributed}. See the proof in \cref{app:fixed-B-large-N}. In \cref{app:explicit-expansion}, we further show that under the stronger moment conditions, the fixed-\(B\) bias admits the expansion \(\mathbb E[\widehat\vp_{\mathrm{PDA},N}]-\vp=\boldsymbol\kappa(B)/N+\gO_B(N^{-2})\) as \(N\to\infty\), and is therefore \(\gO_B(N^{-1})\). Although \(\boldsymbol\kappa(B)\) need not equal the pooled coefficient \(\vc/B\) at finite \(B\), \(\boldsymbol\kappa(B)=\vc/B+\gO(B^{-2})\) as \(B\to\infty\).

\section{Experimental results}
\label{sec:experimental-results}
To evaluate the empirical effectiveness, we compare PDA against four baselines. \emph{Uniform averaging} is included to empirically test our theoretical finding that averaging local empirical NPG directions does not eliminate their bias. \emph{FedNPG-ADMM}, discussed in~\cref{sec:related-work}, is a closely related data-parallel distributed NPG method. 
Because it is agnostic to the particular NPG solver, it can be combined directly with a Woodbury-based implementation. We also consider the \emph{Single NPG} and \emph{Pooled NPG}, where the former computes an empirical NPG direction using the same batch size as one distributed worker and the latter computes a single direction using all samples collected across the workers. These two baselines provide practical reference points: an effective distributed method should improve upon the local estimator and ideally approach the pooled estimator. 
To isolate the effect of the distributed aggregation rule, all methods are implemented on top of RAT \citep{rat}, a Woodbury based NPG algorithm.

We evaluate the methods on four MuJoCo tasks \citep{todorov2012mujoco}, involving continuous control of simulated physical systems from vectorized observations, and four Procgen tasks \citep{cobbe2019procgen}, involving discrete control from pixel observations. For all cases, actor and critic share the same neural network architecture but hold separate parameters, and we train the critic centrally.

\begin{figure*}[h]
    \centering
    \begin{subfigure}[b]{0.495\textwidth}
        \centering
        \includegraphics[width=\textwidth]{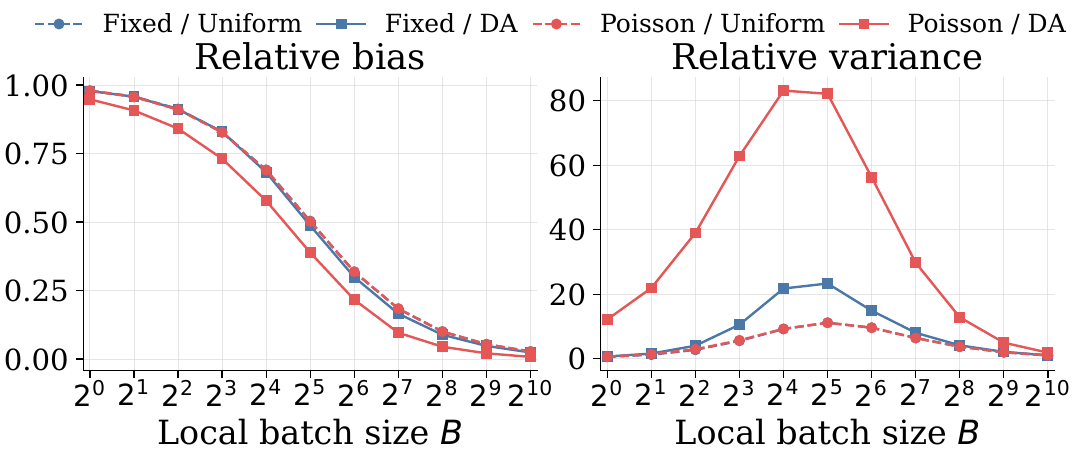}
        \caption{\(B\in\{2^0,\ldots,2^{10}\}\), $N=8$}
        \label{fig:bias-variance-varying-B}
    \end{subfigure}
    \hfill
    \begin{subfigure}[b]{0.495\textwidth}
        \centering
        \includegraphics[width=\textwidth]{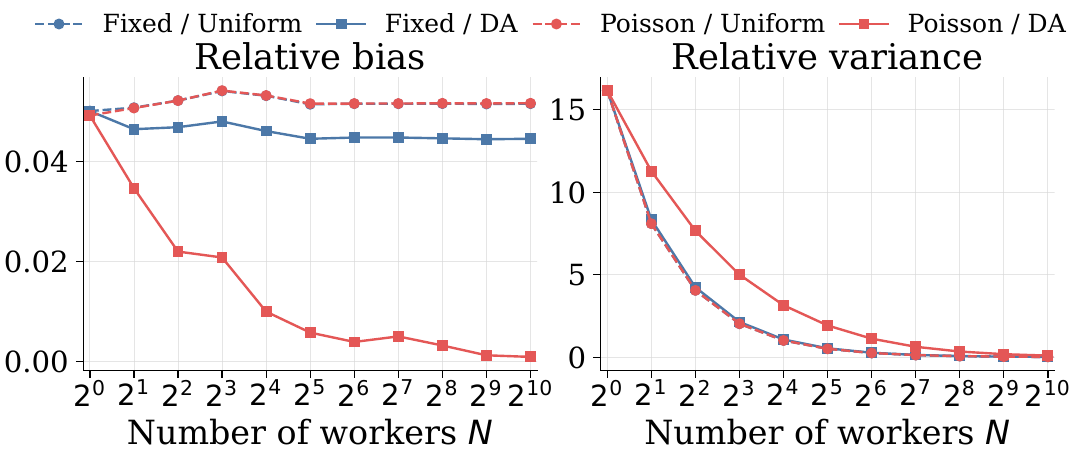} 
        \caption{$B=512$, \(N\in\{2^0,\ldots,2^{10}\}\)}
        \label{fig:bias-variance-varying-N}
    \end{subfigure}
    \caption{Relative bias and variance of aggregated NPG directions on StarPilot.}
    \label{fig:bias-variance}
\end{figure*}

Unless otherwise stated, we use Fisher damping coefficient \(0.1\) for MuJoCo and \(0.5\) for Procgen, \(N=8\), and \(B=512\). PDA and the single and pooled NPG estimators follow the Poissonized sampling model to match the setting in our theoretical analysis. Thus, \(B=512\) is the expected local batch size, and the pooled estimator has expected batch size \(NB=4096\). Uniform averaging and FedNPG-ADMM instead use fixed local batches of \(B=512\) samples, reflecting their conventional implementations. 
We separately provide a four-way estimator study in~\cref{fig:bias-variance} and a sampling schemes ablation in \cref{app:pois-ablation}, showing that the combination of determinantal averaging and Poissonization produces the most bias reduction effect and performance gain.
Full implementation details and hyperparameters are provided in~\cref{app:experimental_details}.

\begin{figure*}[t]
    \centering
    \includegraphics[width=1\textwidth]{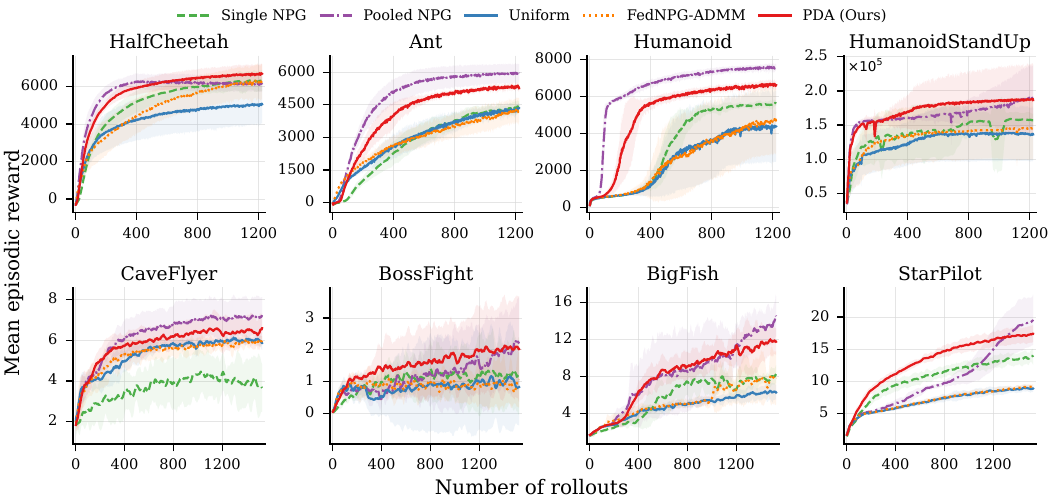}
    \caption{Training performance for $N = 8$ workers and $B = 512$. Curves show the mean and one standard deviation over 5 seeds. Procgen curves are smoothed with a 25-update running average.}
    \label{fig:det_plain_performance}
\end{figure*}

\paragraph{Training performance.}
\cref{fig:det_plain_performance} reports the training mean episodic rewards across the eight tasks. PDA is the strongest distributed method across all eight environments and most consistently approaches the performance of Pooled NPG. It substantially outperforms uniform averaging on most tasks. 
Uniform averaging, by contrast, provides limited and inconsistent improvement over Single NPG. It outperforms Single NPG on only a small subset of the tasks and performs similarly or worse on the remainder. This behavior is consistent with our theoretical analysis: averaging retains their systematic local-estimator bias, preventing the additional workers from being fully translated into improved policy updates, demonstrating the practical limitation motivating our bias-aware aggregation method.
FedNPG-ADMM generally performs similarly to uniform averaging and remains below PDA across the evaluated tasks. Following its original formulation, FedNPG-ADMM performs a single ADMM round per policy update to maintain communication efficiency. Consequently, the consensus problem is not solved to convergence at each update, which may limit how closely its direction approximates Pooled NPG and helps explain its similarity to uniform averaging. 

\begin{figure*}[h]
    \centering
    \includegraphics[width=\textwidth]{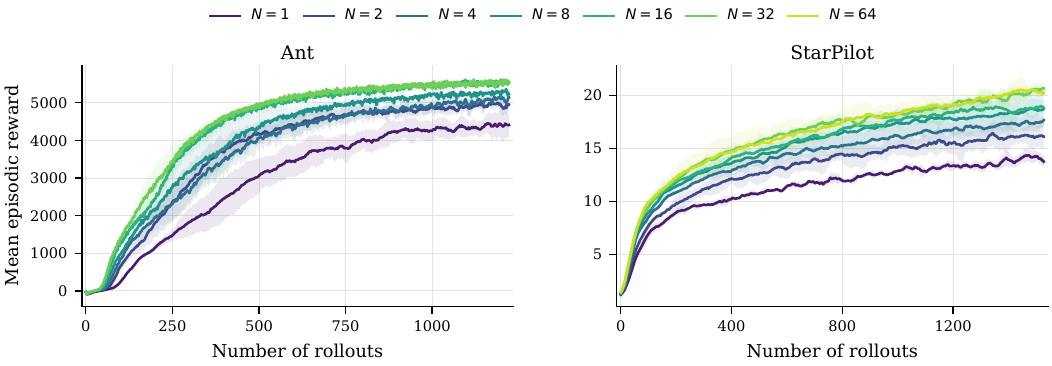}
   \caption{Effect of the number of workers $N$ on PDA with $B = 512$, $\lambda = 0.1$ on Ant and StarPilot.}
\label{fig:varying-N}
\end{figure*}

\paragraph{Scaling the number of workers.}
\cref{fig:varying-N} evaluates PDA on Ant and StarPilot with damping \(\lambda=0.1\), expected local batch size \(B=512\), and varying \(N\). Performance improves consistently through \(N=16\) on Ant and \(N=32\) on StarPilot, while the next evaluated worker count achieves similar performance rather than further gains. This behavior is consistent with diminishing returns: for fixed \(B\), PDA's finite-worker ratio bias decays as $\gO(1/N)$, so each doubling of \(N\) produces a smaller absolute correction. Once aggregation error is no longer the dominant source of error, further improvements in direction estimation may not translate into measurable return gains. Nevertheless, PDA converts additional workers into performance improvements over a substantial range while keeping each sample-space problem at the local size \(B\), which is useful when per-device memory or computation is limited.

\paragraph{Bias--variance analysis.}
We isolate the estimator behavior at a fixed checkpoint of a trained StarPilot policy (\cref{fig:bias-variance}). 
A high-accuracy reference NPG direction is constructed from \(12{,}800\) transitions using an FP64 Cholesky solve. We evaluate the four combinations of fixed or Poisson sampling and uniform or determinantal averaging in two complementary regimes: fixed \(N=8\) with \(B\in\{2^0,\ldots,2^{10}\}\), and fixed \(B=512\) with \(N\in\{2^0,\ldots,2^{10}\}\), using \(\lambda=0.5\). Each configuration is repeated \(8000\) times. 
Let $\widehat{\mathbf{u}}_r$ be the aggregated NPG direction in repetition $r$, $\overline{\mathbf{u}}=R^{-1}\sum_{r=1}^{R}\widehat{\mathbf{u}}_r$, and $\mathbf{u}_\star$ the reference direction. We report the relative variance $\widehat{V}_{\mathrm{rel}}=\bigl[(R-1)\lVert\mathbf{u}_\star\rVert_2^2\bigr]^{-1}\sum_{r=1}^{R}\lVert\widehat{\mathbf{u}}_r-\overline{\mathbf{u}}\rVert_2^2$ and relative bias $\widehat{b}_{\mathrm{rel}}=\sqrt{\lVert\overline{\mathbf{u}}-\mathbf{u}_\star\rVert_2^2/\lVert\mathbf{u}_\star\rVert_2^2 - \widehat{V}_{\mathrm{rel}}/R}$.

The bias trends qualitatively agree with the two theoretical regimes. For fixed \(N\), PDA's bias decreases as \(B\) grows, consistent with its large-batch bias expansion. Uniform averaging also improves as each local estimator is less biased. More notably, for fixed \(B\), its bias continues to decrease as workers are added, consistent with many-worker consistency, whereas the other schemes approach higher plateaus. This regime is particularly relevant in practice because scaling \(N\) is computationally cheaper than scaling \(B\). Across both sweeps, PDA generally attains the lowest bias, confirming the joint role of its two components. Specifically, determinant weighting with fixed-size batches provides a modest reduction, while Poisson sampling with uniform averaging behaves similarly to fixed-batch uniform averaging. The strongest reduction arises when Poissonization and determinant weighting are combined.

Variance is reported as a secondary diagnostic. 
PDA generally exhibits the largest relative variance, which dominates the squared relative bias in the corresponding mean squared error. To understand the cause of the higher variance, we investigate the variance difference between PDA and uniform averaging (\cref{app:variance-source}). The decomposition shows that about 90\% of the difference comes from the dispersion of the determinant weights, whereas the rest comes from the effect of pairing the weight to its own direction, the same mechanism that leads to the bias reduction. In \cref{app:bias-variance-return}, we show that to the leading order in $B$, the expected single-step return difference between PDA and uniform averaging is determined by their difference in bias, and the variance only enters at higher order. The results from the Starpilot checkpoint (\cref{fig:return-effect}) suggest that the performance gain of PDA can arise from its attenuation of the bias that opposes the return ascent direction. Together with the earlier experiments, this evidence shows that bias limits the performance more than variance does, in the empirical setting studied here.

\begin{figure*}[h]
    \centering
    \includegraphics[width=\textwidth]{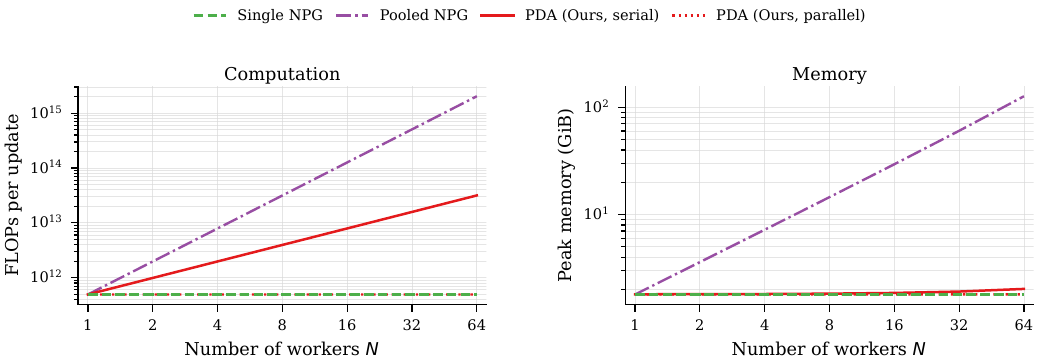}
    \caption{Analytical computation and memory cost per update as a function of the number of workers $N$, with $B = 512$ and $P = 938{,}719$ policy parameters.}
\label{fig:rat-complexity}
\end{figure*}

\paragraph{Computational scaling.}
\cref{fig:rat-complexity} compares the expected FLOPs and nominal peak memory per update for four implementations. PDA (parallel) reports the per-worker cost under concurrent execution, whereas PDA (serial) executes the \(N\) local computations sequentially on one device, representing a single-machine simulation of the distributed procedure. Each worker's local sample count is modeled as \(\textnormal{K}_i \sim \mathrm{Poisson}(B)\) with \(B=512\). Specifically, expected FLOPs are computed from the exact Poisson moments without sampling realized counts, while memory is evaluated at \(\textnormal{K}_i=B\). The results are derived analytically from operation counts and tensor dimensions rather than wall-clock measurements, avoiding hardware- and implementation-dependent effects. 

Consistent with the sample-space complexity discussed in~\cref{sec:related-work}, the computation of Pooled NPG grows approximately quadratically with \(N\), while its memory grows approximately linearly. Parallel PDA remains close to the constant cost of Single NPG because each worker continues to process only \(B\) samples. Serial PDA requires computation that grows linearly with \(N\), but keeps the local solver memory nearly constant. 
Together with the findings in~\cref{fig:varying-N}, this provides a practical route for scaling Woodbury-based empirical NPG: parallel execution maintains approximately constant per-worker cost, subject to communication overhead; when only one device is available, the same local computations can instead be executed serially, trading additional computation time for improved performance while retaining approximately single-worker solver memory (see~\cref{app:wall-clock-time-memory} for measured single-GPU results).

\section{Limitations and Conclusion}
\paragraph{Limitations.}
Our theory compares PDA and pooled empirical NPG under a common damping parameter \(\lambda\) and targets the population damped NPG direction. In practice, however, the smaller local Fisher estimates used by PDA may require stronger damping for numerical stability than the pooled Fisher. 
Moreover, under Poissonization, small damping can amplify variation in determinant weights across workers, limiting how aggressively \(\lambda\) can be reduced. 
Our bias analysis is asymptotic in \(B\), and its remainder constants depend on \(d\) and \(\lambda\). At the batch sizes used in our experiments, the leading-order term describes the local bias accurately but accounts for only part of PDA's bias for larger \(N\) (\cref{app:leading-order-accuracy}), and we do not quantify the batch size beyond which the expansion is accurate.
Similarly, our analysis of how bias affects the return is limited to a single update to leading order, and the condition under which PDA improves the expected return is verified empirically rather than guaranteed in general (\cref{app:bias-variance-return}).
Extending the theory to adaptive damping, finite-$B$ guarantees, and multi-step convergence are left for future work.

\paragraph{Conclusion.}
We studied data-parallel empirical NPG in the sample-space (Woodbury) regime and showed that finite-sample bias is a fundamental obstacle to naive distribution. Uniform averaging of local directions keeps the $\gO(B^{-1})$ local bias no matter how many workers are added. We proposed Poissonized Determinantal Averaging (PDA), which draws Poisson local sample counts and combines local NPG directions with normalized determinant weights, both obtained from the sample space instead of the parameter space. PDA keeps solvers fully local and communicates only one direction and one scalar per worker, while reduces the leading bias to $\gO((NB)^{-1})$ and recovers the full leading bias coefficient of pooled empirical NPG under large $B$ regime. On MuJoCo and Procgen, PDA consistently outperforms uniform averaging and FedNPG-ADMM and most closely approaches pooled NPG. It does so at roughly single-worker per-device cost, and can run serially at near-constant solver memory. 

\section*{AI use statement}
In this work, generative AI assisted us in reviewing and proofreading theoretical models, checking mathematical formulations, refining hypotheses, implementing methods, polishing writing, and writing code. Generative AI was not used to provide critical ingredients for proving mathematical claims, generate synthetic datasets, design or provide feedback on research methodology or experiments, assist with translation, clean or reformat datasets, support qualitative or thematic data analysis, or interpret results. We manually reviewed and verified all AI-assisted theoretical content, code implementations, and writing. We take responsibility for the final content of this work, including text, claims, and artifacts produced with the aid of generative AI.

\section*{Reproducibility statement}
PDA is described in \cref{sec:poisson-da}, and the main theoretical results are presented in \cref{sec:theoretic-results}. Detailed proofs and derivations are provided in \crefrange{app:local-bias}{app:sample-space}. Implementation and experimental details are documented in \cref{app:experimental_details}. Code is provided in the supplementary materials.

\section*{Acknowledgments}
This work was supported in part by the Engineering and Physical Sciences Research Council (EPSRC)
through the AI Hub in Generative Models [grant number EP/Y028805/1]. 

\bibliography{iclr2027_conference}
\bibliographystyle{iclr2027_conference}


\clearpage
\appendix
\crefalias{section}{appendix}
\crefalias{subsection}{appendix}

\startcontents[appendices]
\section*{Appendix Contents}
\printcontents[appendices]{}{1}{
    \setcounter{tocdepth}{2}
}
\clearpage
\section{Local, uniform-average, and pooled bias}
\label{app:local-bias}

Throughout the appendices, the policy parameter is fixed and all population
quantities and estimators retain their definitions in the main text.
In particular, $\mG=(\mF+\lambda \mI)^{-1}$, $\vp=\mG\vg$,
$\bm{\Delta}_i=\widehat \mF_i-\mF$, and $\bm{\delta}_i=\widehat \vg_i-\vg$.
We use Euclidean vector norms and operator matrix norms. Constants implicit
in $\gO(\cdot)$ may depend on the fixed population, $d$, and $\lambda$.
Additional dependence on fixed $N$ or fixed $B$ is indicated by a subscript.

\subsection{Moment identities used in the proof}

\begin{lemma}[Centered Poisson moments]
\label{lem:app-poisson-moments}
Under the sampling scheme of \cref{sec:poisson-da} and
\cref{eq:bias-moment-assumption},
\begin{align}
\mathbb E[\bm{\Delta}_i\mG\bm{\Delta}_i]
&=\frac1B\int_{\mathcal X}\vh(x)\vh(x)^\top \mG\vh(x)\vh(x)^\top\,\nu_\vtheta(dx),\label{eq:app-second-F}\\
\mathbb E[\bm{\Delta}_i\mG\bm{\delta}_i]
&=\frac1B\int_{\mathcal X}\vh(x)\vh(x)^\top \mG\vh(x)y(x)\,\nu_\vtheta(dx),\label{eq:app-second-cross}\\
\mathbb E[\bm{\Delta}_i\mG\bm{\Delta}_i\mG(\bm{\delta}_i-\bm{\Delta}_i \vp)]
&=\frac1{B^2}\int_{\mathcal X}\vh(x)\vh(x)^\top \mG\vh(x)\vh(x)^\top \mG
\bigl[\vh(x)y(x)-\vh(x)\vh(x)^\top \vp\bigr]\,\nu_\vtheta(dx).
\label{eq:app-third}
\end{align}
Moreover, as $B\to\infty$,
\begin{equation}
\mathbb E\|\bm{\Delta}_i\|^4+\mathbb E\|\bm{\delta}_i\|^4=\gO(B^{-2}).
\label{eq:app-fourth}
\end{equation}
The same second-moment rule applies to any bilinear expression in entries
of $\bm{\Delta}_i$ and $\bm{\delta}_i$: its expectation is $B^{-1}$ times the
corresponding raw single-mark product. For three centered entries the
factor is $B^{-2}$.
\end{lemma}

\subsection{Proof of \cref{prop:local-npg-bias}}
\label{app:local-npg-bias-proof}
\begin{proof}
The local NPG error admits the following representation
\begin{equation}
    \widehat \vp_i-\vp
    =
    (\widehat \mF_i+\lambda \mI)^{-1}
    \left(
        \bm{\delta}_i-\bm{\Delta}_i \vp
    \right).
    \label{eq:local-error-identity}
\end{equation}
Iterating the resolvent identity three times gives the finite, exact identity
\begin{align}
(\widehat \mF_i+\lambda \mI)^{-1}
={}&\mG-\mG\bm{\Delta}_i\mG+\mG\bm{\Delta}_i\mG\bm{\Delta}_i\mG\notag\\
&-\mG\bm{\Delta}_i\mG\bm{\Delta}_i\mG\bm{\Delta}_i(\widehat \mF_i+\lambda \mI)^{-1}.
\label{eq:app-finite-resolvent}
\end{align}
No small-norm or convergent Neumann-series assumption is needed.
Multiply by $\bm{\delta}_i-\bm{\Delta}_i \vp$ and use
\cref{eq:local-error-identity}. The first term has zero expectation.
By \cref{lem:app-poisson-moments}, the next term has expectation
\begin{align*}
-\mG\mathbb E[\bm{\Delta}_i\mG(\bm{\delta}_i-\bm{\Delta}_i \vp)]
&=\frac1B \mG\int_{\mathcal X}\vh(x)\vh(x)^\top \mG
\bigl[\vh(x)\vh(x)^\top \vp-\vh(x)y(x)\bigr]\,\nu_\vtheta(dx)\\
&=\frac{\vc}{B}.
\end{align*}
The cubic term has expectation $\gO(B^{-2})$ by \cref{eq:app-third}.
Both inverse norms are at most $\lambda^{-1}$, so the expected norm of
the remaining term is at most
\[
\lambda^{-4}\left(
\mathbb E[\|\bm{\Delta}_i\|^3\|\bm{\delta}_i\|]
+\|p\|\mathbb E\|\bm{\Delta}_i\|^4\right)=\gO(B^{-2}).
\]
Here H\"older's inequality bounds the mixed expectation by
$(\mathbb E\|\bm{\Delta}_i\|^4)^{3/4}(\mathbb E\|\bm{\delta}_i\|^4)^{1/4}$.
This proves \cref{eq:local-npg-bias}, including its stated remainder.
\end{proof}

\subsection{Proofs of \cref{cor:uniform-bias} and \cref{cor:pooled-bias}}
\label{app:uniform-pooled-bias-proof}
\begin{proof}
Linearity of expectation and identical worker distributions give
\[
\mathbb E\!\left[\frac1N\sum_{i=1}^N\widehat \vp_i\right]-\vp
=\mathbb E[\widehat \vp_1]-\vp.
\]
\cref{prop:local-npg-bias} proves the uniform-average claim.
For pooling, the estimator referred to in \cref{cor:pooled-bias}
is explicitly
\[
\widehat \vp_{\mathrm{pool}}
=\left(\lambda \mI+\frac1N\sum_{i=1}^N\widehat \mF_i\right)^{-1}
\left(\frac1N\sum_{i=1}^N\widehat \vg_i\right).
\]
The total count $\sum_i\textnormal{K}_i$ is Poisson with mean $NB$; conditional on this
count, the pooled marks are i.i.d.\ with law $\nu_\vtheta$.
Both pooled sums are normalized by $NB$. Thus the pooled pair has exactly
the one-worker distribution with $B$ replaced by $NB$.
Applying the proposition with this intensity proves \cref{eq:pooled-bias}.
\end{proof}

\subsection{Proof of \cref{lem:app-poisson-moments}}
\begin{proof}
Conditioning on the count gives
$\mathbb E \textnormal{K}_i=B$ and
$\mathbb E[\textnormal{K}_i(\textnormal{K}_i-1)]=B^2$.
In the product of two empirical sums, equal sample indices contribute the
raw single-mark product with coefficient $B^{-1}$; unequal indices
contribute the product of the population means. Centering removes the
latter, proving \cref{eq:app-second-F} and \cref{eq:app-second-cross}.
For three centered sums, all terms with an index appearing only once
cancel. Only the common-index contribution remains, with coefficient
$B/B^3=B^{-2}$, proving \cref{eq:app-third}.

For completeness, for any coordinate function $f$ of $\vh\vh^\top$ or $\vh y$,
direct expansion of the fourth centered moment gives
\begin{align*}
&\mathbb E\left[
\frac1B\sum_{r=1}^{\textnormal{K}_i}f(\textnormal{X}_{ir})-\int_{\mathcal X}f\,d\nu_\vtheta
\right]^4\\
&\qquad=\frac1{B^3}\int_{\mathcal X}f^4\,d\nu_\vtheta
+\frac3{B^2}\left(\int_{\mathcal X}f^2\,d\nu_\vtheta\right)^2.
\end{align*}
The two terms correspond respectively to one block of four indices and
two blocks of two. The assumed fourth moments of $\vh\vh^\top$ and $\vh y$
are precisely controlled by \cref{eq:bias-moment-assumption}.
Finite-dimensional norm equivalence now proves \cref{eq:app-fourth}.
\end{proof}

\section{Exact determinant, adjugate, and shared-sample identities}
\label{app:det-identity}

The following identities (\cref{lem:app-base}, \cref{lem:poisson-det-identity}, and \cref{cor:poisson-adjugate-identity}) are a specialization of the determinant-preserving Poisson framework of \citet[Lemma~5]{double_descent}. We give alternative proof in our setting for completeness. \cref{prop:shared-sample-weighted-identity} can be derived from the determinant-preserving identities for jointly sampled pairs of \citet[Lemmas~4--5]{double_descent}. We give an alternative proof based on the Poisson--Mecke formula~\citep[Chapter~4]{last2017lectures}.

\subsection{A determinant identity with a deterministic base}
\label{app:det-identity-deterministic-base}

\begin{lemma}[Deterministic positive-definite base]
\label{lem:app-base}
Suppose that
\begin{equation}
    \int_{\mathcal X}\|\vh(x)\|^2\,\nu_\vtheta(dx)<\infty.
    \label{eq:second-moment}
\end{equation}
Under the Poisson sampling scheme, for every
deterministic $\mR\succ0$,
\begin{equation}
\mathbb E[\det(\mR+\widehat \mF_i)]=\det(\mR+\mF).
\label{eq:app-base-det}
\end{equation}
Here $\mR$ is the arbitrary base already used in the main-text proof sketch;
it does not change the population Fisher or damping.
\end{lemma}

\begin{proof}[Proof of \cref{lem:app-base}]
Conditional on $\textnormal{K}_i=m$, Gram--Cauchy--Binet gives
\begin{align}
\det(\mR+\widehat \mF_i)
={}&\det(\mR)\sum_{k=0}^d B^{-k}
\sum_{1\le r_1<\cdots<r_k\le m}
\det\!\left[\vh(\textnormal{X}_{ir_a})^\top \mR^{-1}\vh(\textnormal{X}_{ir_b})\right]_{a,b=1}^k.
\label{eq:app-cauchy-binet}
\end{align}
The empty determinant is one and a sum over unavailable indices is zero.
For a symmetric nonnegative kernel $f$ of $k$ marks, conditioning on $\textnormal{K}_i$
and using its factorial moment yields
\begin{align}
&\mathbb E\sum_{1\le r_1<\cdots<r_k\le \textnormal{K}_i}
f(\textnormal{X}_{ir_1},\ldots,\textnormal{X}_{ir_k})\notag\\
&\qquad=\frac{\mathbb E[(\textnormal{K}_i)_k]}{k!}
\int_{\mathcal X^k}f(x_1,\ldots,x_k)\prod_{a=1}^k\nu_\vtheta(dx_a)
=\frac{B^k}{k!}\int_{\mathcal X^k}f\,d\nu_\vtheta^{\otimes k}.
\label{eq:app-factorial}
\end{align}
Consequently,
\begin{align}
\mathbb E\det(\mR+\widehat \mF_i)
=\det(\mR)\sum_{k=0}^d\frac1{k!}
\int_{\mathcal X^k}
\det\!\left[\vh(x_a)^\top \mR^{-1}\vh(x_b)\right]_{a,b=1}^k
\prod_{a=1}^k\nu_\vtheta(dx_a).
\label{eq:app-integral-det}
\end{align}
To identify this last expression, expand each Gram determinant by
Cauchy--Binet into squared coordinate minors of $\mR^{-1/2}\vh(x_a)$.
Expanding the two determinants in each square into permutations and
integrating each independent column gives $k!$ times the corresponding
principal minor of $\mR^{-1/2}\mF\mR^{-1/2}$. Summing the principal minors
over $k$ is exactly $\det(\mI+\mR^{-1/2}\mF\mR^{-1/2})$.
Multiplication by $\det(\mR)$ proves \cref{eq:app-base-det}.
All integrals are finite because Hadamard's inequality gives
\[
0\le\det\!\left[\vh(x_a)^\top \mR^{-1}\vh(x_b)\right]_{a,b=1}^k
\le\|\mR^{-1}\|^k\prod_{a=1}^k\|\vh(x_a)\|^2.
\]
Thus only the second score moment is needed, irrespective of $d$.
\end{proof}

\begin{lemma}[Poisson determinant identity]
\label{lem:poisson-det-identity}
Under \cref{eq:second-moment} and the Poisson construction of
\cref{sec:poisson-da},
\begin{equation}
    \mathbb E[D_i]
    =
    \mathbb E\!\left[
        \det(\widehat \mF_i+\lambda \mI)
    \right]
    =
    \det(\mF+\lambda \mI)
    =
    D.
    \label{eq:poisson-det-identity}
\end{equation}
\end{lemma}

\begin{proof}[Proof of \cref{lem:poisson-det-identity}]
Apply \cref{lem:app-base} with $\mR=\lambda \mI$.
\end{proof}

\subsection{Poisson adjugate identity}
\label{app:adjugate-identity}

\begin{corollary}[Poisson adjugate identity]
\label{cor:poisson-adjugate-identity}
Under the assumptions of
\cref{lem:poisson-det-identity},
\begin{equation}
    \mathbb E\!\left[
        \operatorname{adj}(\widehat \mF_i+\lambda \mI)
    \right]
    =
    \operatorname{adj}(\mF+\lambda \mI).
    \label{eq:poisson-adjugate-identity}
\end{equation}
Equivalently,
\begin{equation}
    \mathbb E\!\left[
        D_i(\widehat \mF_i+\lambda \mI)^{-1}
    \right]
    =
    D(\mF+\lambda \mI)^{-1}.
    \label{eq:poisson-inverse-weighted-identity}
\end{equation}
\end{corollary}

\begin{proof}
For any deterministic vector $\vu$ and $t\ge0$, apply
\cref{lem:app-base} to $\mR=\lambda \mI+t\vu\vu^\top$.
The determinant lemma on both sides and subtraction of the $t=0$
identity give
\[
\mathbb E\!\left[\vu^\top\operatorname{adj}(\widehat \mF_i+\lambda \mI)\vu\right]
=\vu^\top\operatorname{adj}(F+\lambda \mI)\vu.
\]
The adjugates are positive semidefinite. Their diagonal entries have
finite expectation by taking $\vu=\ve_j$; absolute off-diagonal entries are
bounded by half the sum of the corresponding diagonal entries.
Thus all entries are integrable, and polarization proves
\cref{eq:poisson-adjugate-identity}. The equality
$\operatorname{adj}(\widehat \mF_i+\lambda \mI)
=D_i(\widehat \mF_i+\lambda \mI)^{-1}$ proves
\cref{eq:poisson-inverse-weighted-identity}.
The argument also proves the adjugate identity for every deterministic
positive-definite base $\mR$ by starting with $\mR+t\vu\vu^\top$.
\end{proof}

\subsection{Shared-sample determinant-weighted identity}
\label{app:shared-sample-identity}

\begin{proposition}[Shared-sample determinant-weighted identity]
\label{prop:shared-sample-weighted-identity}
Suppose that $\widehat \mF_i$ and $\widehat \vg_i$ are constructed from the
same Poisson samples as in \cref{sec:poisson-da}, and assume
\begin{equation}
    \int_{\mathcal X}
    \bigl(1+\|\vh(x)\|^2\bigr)
    \|\vh(x)y(x)\|
    \,\nu_\vtheta(dx)
    <\infty.
    \label{eq:shared-identity-moment}
\end{equation}
Then
\begin{equation}
    \mathbb E\!\left[
        D_i\widehat \vp_i
    \right]
    =
    D\vp.
    \label{eq:shared-weighted-numerator}
\end{equation}

\end{proposition}

\begin{proof}
The Poisson--Mecke equation (\citealp[Chapter~4]{last2017lectures})
applied to the sample sum in $\widehat \vg_i$ gives
\begin{align}
\mathbb E[D_i\widehat \vp_i]
&=\int_{\mathcal X}\mathbb E\!\left[
\operatorname{adj}\!\left(\widehat \mF_i+\lambda \mI+
\frac1B\vh(x)\vh(x)^\top\right)\vh(x)y(x)\right]\nu_\vtheta(dx).
\label{eq:app-mecke}
\end{align}
In this finite-intensity setting, the formula follows directly by
conditioning on $\textnormal{K}_i=m$: symmetry replaces the sum by $m$ times its
first term, and
$m\mathbb P(\textnormal{K}_i=m)/B=\mathbb P(\textnormal{K}_i=m-1)$ leaves an independent
Poisson batch after the selected mark is removed.

By the adjugate identity with base
$\lambda \mI+B^{-1}\vh(x)\vh(x)^\top$, the expectation inside
\cref{eq:app-mecke} is
$\operatorname{adj}(\mF+\lambda \mI+B^{-1}\vh(x)\vh(x)^\top)\vh(x)y(x)$.
Sherman--Morrison and the determinant lemma give
\begin{align}
&\operatorname{adj}\!\left(\mF+\lambda \mI+\frac1B\vh(x)\vh(x)^\top\right)\notag\\
&\qquad=D\mG+\frac DB\left[
\bigl(\vh(x)^\top \mG\vh(x)\bigr)\mG-\mG\vh(x)\vh(x)^\top \mG\right].
\label{eq:app-adj-update}
\end{align}
The term in brackets annihilates $\vh(x)y(x)$, since
\[
\bigl(\vh(x)^\top \mG\vh(x)\bigr)\mG\vh(x)y(x)
-\mG\vh(x)\bigl(\vh(x)^\top \mG\vh(x)\bigr)y(x)=0.
\]
Integration therefore yields
$\mathbb E[D_i\widehat \vp_i]=D\mG\vg=D\vp$, as required.

Here is an explicit integrability justification. The added-point adjugate
is positive semidefinite, so its operator norm is bounded by its trace.
Its expected trace equals the trace of the right-hand side of
\cref{eq:app-adj-update}, which is bounded by
\[
D\operatorname{tr}(\mG)
+\frac DB\|\mG\|\operatorname{tr}(\mG)\|\vh(x)\|^2.
\]
Multiplication by $\|\vh(x)y(x)\|$ is integrable under
\cref{eq:shared-identity-moment}. Mecke applied first to the nonnegative
norm bound justifies all signed/vector expectation exchanges above.
\end{proof}

The cancellation uses the scalar-multiple structure of each gradient atom
$\vh(x)y(x)$. It does not follow merely from Fisher--gradient dependence or
unbiasedness of the two empirical sums separately.

\section{Finite-worker ratio bias and many-worker consistency}
\label{app:finite-N-ratio}

\cref{lem:poisson-det-identity} gives
\[
    \mathbb E[D_i]=D,
\]
while \cref{prop:shared-sample-weighted-identity} gives
\[
    \mathbb E[D_i\widehat \vp_i]=D\vp.
\]
Together they imply the exact centering property
\begin{equation}
    \mathbb E\!\left[D_i(\widehat \vp_i-\vp)\right]=0.
    \label{eq:pda-exact-centering}
\end{equation}
Define
\[
    \rvz_i:=D_i(\widehat \vp_i-\vp),
    \qquad
    \ru_i:=D_i-D.
\]
Then PDA can be written exactly as the centered random ratio
\begin{equation}
    \widehat \vp_{\mathrm{PDA},N}-\vp
    =
    \frac{N^{-1}\sum_i \rvz_i}
         {D+N^{-1}\sum_i \ru_i}.
    \label{eq:pda-centered-ratio}
\end{equation}
The exact centering \cref{eq:pda-exact-centering} and the representation
\cref{eq:pda-centered-ratio} are used throughout this section. In particular,
\[
\frac1N\sum_{i=1}^ND_i\ge\lambda^d>0.
\]

\subsection{Proof of \cref{cor:many-worker-consistency}}
\label{app:fixed-B-large-N}
The almost sure convergence follows the argument of \citet[Corollary~3]{derezinski2019distributed}. We adapt the proof for Poissonized empirical NPG here.
\begin{proof}
The strong law applied separately to the integrable i.i.d.\ numerator
and denominator gives
\[
\frac1N\sum_{i=1}^ND_i\widehat \vp_i\longrightarrow D\vp,
\qquad
\frac1N\sum_{i=1}^ND_i\longrightarrow D
\quad\text{almost surely}.
\]
Their ratio converges to $\vp$. To pass to expectations under
$\mathbb E\!\left[
D_i\|\widehat g_i\|^{1+\epsilon}
\right]
<\infty$
, convexity and $\|\widehat \vp_i\|\le
\lambda^{-1}\|\widehat \vg_i\|$ imply
\begin{align*}
\|\widehat \vp_{\mathrm{PDA},N}\|^{1+\epsilon}
&\le\lambda^{-(1+\epsilon)}\sum_{i=1}^Nw_i
\|\widehat \vg_i\|^{1+\epsilon}\\
&\le\frac1{N\lambda^{d+1+\epsilon}}
\sum_{i=1}^ND_i\|\widehat \vg_i\|^{1+\epsilon}.
\end{align*}
The expectation is bounded uniformly in $N$, proving uniform integrability
and hence convergence in expectation.
\end{proof}

\subsection{An explicit expansion when the Poisson intensity is fixed}
\label{app:explicit-expansion}
\begin{proposition}[Fixed-$B$ ratio coefficient]
\label{prop:app-fixed-B-ratio}
Under the exact identities, let $B>0$ be fixed, and suppose
\begin{equation}
\mathbb E|D_i-D|^4+
\mathbb E\|D_i(\widehat \vp_i-\vp)\|^4<\infty.
\label{eq:app-fixed-B-moments}
\end{equation}
Then, as $N\to\infty$,
\begin{align}
\mathbb E[\widehat \vp_{\mathrm{PDA},N}]-\vp
&=-\frac{\mathbb E[D_1(\widehat \vp_1-\vp)(D_1-D)]}{ND^2}
+\gO_B(N^{-2})\notag\\
&=\frac{\vp\operatorname{Var}(D_1)-
\operatorname{Cov}(D_1\widehat \vp_1,D_1)}{ND^2}
+\gO_B(N^{-2}).
\label{eq:app-fixed-B-coefficient}
\end{align}
The covariance is taken componentwise in its vector argument.
\end{proposition}

\begin{proof}
Use the following exact reciprocal identity, with all averages left in
their original notation:
\begin{align}
\frac1{N^{-1}\sum_iD_i}
={}&\frac1D-\frac{N^{-1}\sum_i(D_i-D)}{D^2}
+\frac{(N^{-1}\sum_i(D_i-D))^2}{D^3}\notag\\
&-\frac{(N^{-1}\sum_i(D_i-D))^3}
{D^3(N^{-1}\sum_iD_i)}.
\label{eq:app-reciprocal}
\end{align}
Multiplying by $N^{-1}\sum_iD_i(\widehat \vp_i-\vp)$, the constant term
has zero expectation. Independence and centering give
\begin{align}
&\mathbb E\!\left[
\left(\frac1N\sum_iD_i(\widehat \vp_i-\vp)\right)
\left(\frac1N\sum_j(D_j-D)\right)\right]
=\frac1N\mathbb E[D_1(\widehat \vp_1-\vp)(D_1-D)],\label{eq:app-worker-cov}\\
&\mathbb E\!\left[
\left(\frac1N\sum_iD_i(\widehat \vp_i-\vp)\right)
\left(\frac1N\sum_j(D_j-D)\right)^2\right]
=\frac1{N^2}\mathbb E[D_1(\widehat \vp_1-\vp)(D_1-D)^2].
\label{eq:app-worker-third}
\end{align}
In each expansion, an index that occurs only once has zero contribution.
Each centered worker average has fourth moment $\gO_B(N^{-2})$:
the nonzero fourth-order index patterns are one repeated index or two
paired indices. Therefore the expected norm of the last reciprocal term,
after multiplication by the numerator, is at most
\begin{align*}
\frac1{D^3\lambda^d}
&\left(\mathbb E\left\|\frac1N\sum_iD_i(\widehat \vp_i-\vp)\right\|^4\right)^{1/4}\\[-1mm]
&\quad\times\left(\mathbb E\left|\frac1N\sum_i(D_i-D)\right|^4\right)^{3/4}
=\gO_B(N^{-2}).
\end{align*}
This proves the first equality. Expanding its covariance and using
$\mathbb E[D_1\widehat \vp_1]=D\vp$ proves the second.
\end{proof}

The coefficient in \cref{eq:app-fixed-B-coefficient} need not equal
$\vc/B$ for a fixed finite $B$. Matching the pooled coefficient
requires the additional large-$B$ expansion proved below. Holding the
Poisson intensity fixed still leaves the realized count $\textnormal{K}_i$ random;
it is distinct from using a deterministic batch size.

\section{Proof of \cref{thm:joint-da-leading-bias}}
\label{app:fixed-N-da}

\begin{proof}

Fix any $N\ge1$ and assume the moment condition in
\cref{eq:bias-moment-assumption}.
The first-order determinant expansion and normalization give
\begin{align}
D_i&=D\left[1+\operatorname{tr}(\mG\bm{\Delta}_i)\right]
+\text{terms of degree at least two in }\bm{\Delta}_i,\notag\\
w_i&=\frac1N\left[1+\operatorname{tr}(\mG\bm{\Delta}_i)
-\frac1N\sum_{j=1}^N\operatorname{tr}(\mG\bm{\Delta}_j)\right]
+\text{terms of degree at least two}.
\label{eq:app-weight-linear}
\end{align}
The first two degrees of the local direction error are
\[
\mG(\bm{\delta}_i-\bm{\Delta}_i \vp)
-\mG\bm{\Delta}_i\mG(\bm{\delta}_i-\bm{\Delta}_i \vp).
\]
Since $\sum_iw_i=1$, it suffices to expand
$\sum_iw_i(\widehat \vp_i-\vp)$; no expansion of a weight multiplying a
nonzero constant error is needed. The expectation of the local quadratic
term, with constant weight $1/N$, sums to $\vc/B$.
For the remaining quadratic contribution, independence and centering give
\begin{align}
&\frac1N\sum_{i=1}^N\mathbb E\!\left[
\left(\operatorname{tr}(\mG\bm{\Delta}_i)
-\frac1N\sum_j\operatorname{tr}(\mG\bm{\Delta}_j)\right)
\mG(\bm{\delta}_i-\bm{\Delta}_i \vp)\right]\notag\\
&\qquad=\left(1-\frac1N\right)
\mathbb E[\operatorname{tr}(\mG\bm{\Delta}_1)\mG(\bm{\delta}_1-\bm{\Delta}_1\vp)].
\label{eq:app-fixedN-covariance}
\end{align}
\cref{lem:app-poisson-moments} evaluates the last expectation as
\begin{align}
&\frac1B G\int_{\mathcal X}
\operatorname{tr}(\mG\vh(x)\vh(x)^\top)
\bigl[\vh(x)y(x)-\vh(x)\vh(x)^\top p\bigr]\,\nu_\vtheta(dx)\notag\\
&\qquad=\frac1B G\int_{\mathcal X}
\vh(x)\vh(x)^\top G
\bigl[\vh(x)y(x)-\vh(x)\vh(x)^\top p\bigr]\,\nu_\vtheta(dx)
=-\frac{\vc}{B}.
\label{eq:app-rankone-covariance}
\end{align}
Indeed, the vector in brackets is a scalar multiple of $\vh(x)$, and
$\operatorname{tr}(\mG\vh\vh^\top)=\vh^\top \mG\vh$.
Combining the two quadratic contributions yields
\[
\frac{\vc}{B}-\left(1-\frac1N\right)\frac{\vc}{B}
=\frac{\vc}{NB}.
\]

The preceding degree calculation alone is not a remainder estimate.
To justify it, regard the entire estimator as a function of all Fisher
matrices and gradients and use the segment
\[
\lambda \mI+\mF+t\bm{\Delta}_i
=\lambda \mI+(1-t)\mF+t\widehat \mF_i\succeq\lambda \mI,
\qquad 0\le t\le1.
\]
Every inverse along this segment has norm at most $\lambda^{-1}$.
Derivatives of a log determinant are traces of products of these inverses
and the differentiation directions. Derivatives of normalized weights are
finite sums of products of these traces and weights between zero and one.
Consequently, for fixed $N,d,\lambda$, the Fisher derivatives through
order four of a normalized weight times an inverse are uniformly bounded.

First split the estimator into the contribution with every gradient
equal to $g$ and the contribution linear in $\bm{\delta}_1,\ldots,\bm{\delta}_N$.
Expand the former through Fisher degree three and the latter through
Fisher degree two. This is the expansion through total degree three.
The remainder is bounded by a constant, independent of the realizations
and of $B$, times
\begin{equation}
\|\vg\|\left(\sum_i\|\bm{\Delta}_i\|\right)^4
+\left(\sum_i\|\bm{\Delta}_i\|\right)^3\sum_i\|\bm{\delta}_i\|.
\label{eq:app-fixedN-remainder}
\end{equation}
This splitting is needed because derivatives of a direction can depend
linearly on its gradient argument; no uniform bound on sampled gradients
is being assumed.

Every degree-one expectation vanishes. Every degree-three expectation
is $\gO_N(B^{-2})$: terms involving independent workers factor, any
singleton factor has zero mean, and three entries on one worker are
third centered Poisson moments. Finally,
\cref{eq:app-fourth}, H\"older's inequality, and fixed $N$ give expectation
$\gO_N(B^{-2})$ for \cref{eq:app-fixedN-remainder}.
Thus
\[
\mathbb E[\widehat \vp_{\mathrm{PDA},N}]-\vp
=\frac{\vc}{NB}+\gO_N(B^{-2}).
\]

By \cref{cor:pooled-bias},
\[
\mathbb E[\widehat \vp_{\mathrm{pool}}]-\vp
=
\frac{\vc}{NB}
+\gO((NB)^{-2}).
\]
Since $N$ is fixed, $\gO((NB)^{-2})=\gO_N(B^{-2})$.
Subtracting this expansion from the one above therefore gives
\[
\mathbb E[\widehat \vp_{\mathrm{PDA},N}]
-
\mathbb E[\widehat \vp_{\mathrm{pool}}]
=
\gO_N(B^{-2}),
\]
which proves the claimed expectation gap.

\end{proof}
\section{Uniform joint worker--batch bounds and leading coefficients}
\label{app:uniform-da-expansion}

\subsection{Nonasymptotic joint worker--batch bias bound}

\begin{proposition}[Nonasymptotic joint worker--batch bias bound]
\label{prop:joint-da-bias_nonasymptotic}
Suppose that, for all $B\ge B_0>0$, there exist constants $C_1,C_2$
independent of $N$ and $B$ such that
\begin{equation}
    \mathbb E\!\left[
        \left\|
        D_i(\widehat \vp_i-\vp)
        \right\|^2
    \right]
    \le \frac{C_1}{B},
    \quad
    \operatorname{Var}(D_i)
    \le \frac{C_2}{B}.
    \label{eq:det-weight-moment-variance}
\end{equation}
Then, for every $N\ge1$ and $B\ge B_0$,
\begin{equation}
    \left\|
        \mathbb E[\widehat \vp_{\mathrm{PDA},N}]-\vp
    \right\|
    \le
    \frac{\sqrt{C_1C_2}}
    {NB\,\det(\mF+\lambda \mI)\lambda^d}.
    \label{eq:da-nonasymptotic-bias}
\end{equation}
Consequently, the finite-worker bias is uniformly
$\gO((NB)^{-1})$.
\end{proposition}

\begin{proof}
Exact centering gives
\begin{align*}
\mathbb E[\widehat \vp_{\mathrm{PDA},N}]-\vp
&=\mathbb E\!\left[
\left(\frac1N\sum_iD_i(\widehat \vp_i-\vp)\right)
\left(\frac1{N^{-1}\sum_iD_i}-\frac1D\right)\right]\\
&=-\frac1D\mathbb E\!\left[
\frac{(N^{-1}\sum_iD_i(\widehat \vp_i-\vp))
(N^{-1}\sum_i(D_i-D))}{N^{-1}\sum_iD_i}\right].
\end{align*}
Since the denominator is at least $\lambda^d$, Cauchy--Schwarz and
independence yield
\begin{align*}
\|\mathbb E[\widehat \vp_{\mathrm{PDA},N}]-\vp\|
&\le\frac1{D\lambda^d}
\left(\frac{\mathbb E\|D_1(\widehat \vp_1-\vp)\|^2}{N}\right)^{1/2}
\left(\frac{\operatorname{Var}(D_1)}{N}\right)^{1/2}\\
&\le\frac{\sqrt{C_1C_2}}{NB D\lambda^d}.
\end{align*}
This proves \cref{eq:da-nonasymptotic-bias} under the stated
second-moment bounds alone.
\end{proof}

\subsection{A concrete sufficient condition for the uniform expansion}
\label{app:main-theorem-conditions}
For the sharper statement, a sufficient condition, expressed entirely
in the existing marks, is
\begin{equation}
\int_{\mathcal X}
\left(\|\vh(x)\|^2+\|\vh(x)y(x)\|\right)^{4d}\nu_\vtheta(dx)<\infty.
\label{eq:app-uniform-moment}
\end{equation}
Bounded $\vh$ and $\vh y$ are a special case. This is a sufficient, not a
minimal, condition. The dimension-dependent requirement is used only
for the uniform expansion and its determinant moments; it does not
replace the weaker assumptions of the exact identities or the
fixed-worker expansion.

\begin{lemma}[Uniform moments and the one-worker covariance]
\label{lem:app-uniform-moments}
Under \cref{eq:app-uniform-moment}, for every fixed $B_0>0$, uniformly
over $B\ge B_0$,
\begin{align}
\mathbb E\|D_i(\widehat \vp_i-\vp)\|^2+\mathbb E|D_i-D|^2&=\gO(B^{-1}),\label{eq:app-joint-second}\\
\mathbb E\|D_i(\widehat \vp_i-\vp)\|^4+\mathbb E|D_i-D|^4&=\gO(B^{-2}),\label{eq:app-joint-fourth}\\
\mathbb E[D_i(\widehat \vp_i-\vp)(D_i-D)]
&=-\frac{D^2\vc}{B}+\gO(B^{-2}),\label{eq:app-joint-cov}\\
\mathbb E[D_i(\widehat \vp_i-\vp)(D_i-D)^2]&=\gO(B^{-2}).\label{eq:app-joint-third}
\end{align}
\end{lemma}

\subsection{Uniform-in-$N$ refinement}
\label{app:pda-bias-uniform-N}

\begin{proposition}[Uniform-in-$N$ PDA bias expansion]
\label{prop:pda-bias-uniform-N}
Under the same-sample Poisson construction of~\cref{sec:poisson-da} and the higher moment condition in \cref{eq:app-uniform-moment},
as $B \to \infty$,
\begin{equation}
\operatorname{Bias}(\widehat \vp_{\mathrm{PDA},N}) = \mathbb E[\widehat \vp_{\mathrm{PDA},N}]-\vp
=
\frac{\vc}{NB}
+
\gO\left(\frac{1}{NB^2}\right),
\end{equation}
uniformly over $N\ge1$.
Combining this expansion with
\cref{cor:pooled-bias} further gives
\begin{equation}
\mathbb E[\widehat \vp_{\mathrm{PDA},N}]
-
\mathbb E[\widehat \vp_{\mathrm{pool}}]
=
\gO\left(\frac{1}{NB^2}\right),
\end{equation}
uniformly over $N\ge1$.
\end{proposition}

\begin{proof}
Use the exact reciprocal expansion \cref{eq:app-reciprocal} in
\cref{eq:pda-centered-ratio}. The constant term has zero expectation
by exact centering. For the first covariance,
\begin{align*}
&\mathbb E\left[
\left(\frac1N\sum_iD_i(\widehat \vp_i-\vp)\right)
\left(\frac1N\sum_j(D_j-D)\right)
\right]\\
&\qquad=
\frac1{N^2}\sum_i\sum_j
\mathbb E[D_i(\widehat \vp_i-\vp)(D_j-D)].
\end{align*}
For $i\neq j$, independence across workers and centering give
\[
\mathbb E[D_i(\widehat \vp_i-\vp)(D_j-D)]
=
\mathbb E[D_i(\widehat \vp_i-\vp)]
\mathbb E[D_j-D]
=0.
\]
Hence only the $N$ diagonal terms remain, and since the workers are
identically distributed,
\[
\mathbb E\left[
\left(\frac1N\sum_iD_i(\widehat \vp_i-\vp)\right)
\left(\frac1N\sum_j(D_j-D)\right)
\right]
=
\frac1N
\mathbb E[D_1(\widehat \vp_1-\vp)(D_1-D)].
\]
Thus its contribution is
\[
-\frac1{ND^2}\mathbb E[D_1(\widehat \vp_1-\vp)(D_1-D)]
=\frac{\vc}{NB}+\gO\!\left(\frac1{NB^2}\right).
\]
By \cref{eq:app-worker-third} and \cref{eq:app-joint-third}, the
next term is $\gO(N^{-2}B^{-2})$.
Independence, centering, and the second and fourth moments in
\cref{lem:app-uniform-moments} give
\begin{align}
\mathbb E\left\|\frac1N\sum_iD_i(\widehat \vp_i-\vp)\right\|^4
&=\gO(N^{-2}B^{-2}),\notag\\
\mathbb E\left|\frac1N\sum_i(D_i-D)\right|^4
&=\gO(N^{-2}B^{-2}).
\label{eq:app-joint-average-fourth}
\end{align}
Indeed, the same-worker terms are $N^{-3}\gO(B^{-2})$ and the paired
terms are $N^{-2}\gO(B^{-2})$; this also covers $N=1$.
The final reciprocal term is bounded by H\"older and the denominator
lower bound exactly as in \cref{app:finite-N-ratio}, now giving
$\gO(N^{-2}B^{-2})$ uniformly. Combining the three contributions proves
\[
\mathbb E[\widehat \vp_{\mathrm{PDA},N}]-\vp
=\frac{\vc}{NB}+\gO\!\left(\frac1{NB^2}\right)
\quad(N\ge1,\ B\ge B_0).
\]
All constants are independent of $N$ and $B$ in this range. 

By \cref{cor:pooled-bias},
\[
\mathbb E[\widehat \vp_{\mathrm{pool}}]-\vp
=
\frac{\vc}{NB}
+
\gO\!\left(\frac{1}{N^2B^2}\right).
\]
Since $N\ge1$,
\[
\frac{1}{N^2B^2}\le\frac{1}{NB^2}.
\]
Subtracting the two expansions therefore gives
\[
\mathbb E[\widehat \vp_{\mathrm{PDA},N}]
-
\mathbb E[\widehat \vp_{\mathrm{pool}}]
=
\gO\!\left(\frac{1}{NB^2}\right),
\]
uniformly over $N\ge1$.
\end{proof}

\subsection{Proof of \cref{lem:app-uniform-moments}}
\begin{proof}
The exact polynomial identities
\begin{align*}
D_i-D&=\det(F+\lambda \mI+\bm{\Delta}_i)-D,\\
D_i(\widehat \vp_i-\vp)
&=\operatorname{adj}(F+\lambda \mI+\bm{\Delta}_i)
(\bm{\delta}_i-\bm{\Delta}_i \vp)
\end{align*}
show that both quantities are polynomials of total degree at most $d$
in the centered entries of $\bm{\Delta}_i,\bm{\delta}_i$, with no constant term.
This removes any inverse remainder from the present moment calculation.

We spell out the moment accounting. For coordinate functions
$f_1,\ldots,f_k$ selected from the entries of $\vh\vh^\top$ and $\vh y$, the
joint centered Poisson moment is
\begin{align}
&\mathbb E\prod_{a=1}^k
\left(\frac1B\sum_{r=1}^{\textnormal{K}_i}f_a(\textnormal{X}_{ir})
-\int_{\mathcal X}f_a\,d\nu_\vtheta\right)\notag\\
&\quad=\sum_{\substack{\pi\text{ a partition of }\{1,\ldots,k\}\\
                       \text{every block has size at least }2}}
B^{|\pi|-k}\prod_{A\in\pi}
\int_{\mathcal X}\prod_{a\in A}f_a(x)\,\nu_\vtheta(dx).
\label{eq:app-partition-moment}
\end{align}
Here $\pi$ and $A$ are only summation indices for partitions and their
blocks. To verify the formula, expand the empirical sums by equality
patterns among sample indices and use
$\mathbb E[(\textnormal{K}_i)_j]=B^j$; centering cancels exactly the singleton blocks.
Equivalently each block of size $j\ge2$ is a joint cumulant with factor
$B^{1-j}$.

For $k\ge2$, a partition without singletons has at most
$\lfloor k/2\rfloor$ blocks. A degree-$k$ centered product therefore has
expectation $\gO(B^{-\lceil k/2\rceil})$, uniformly for $B\ge B_0$.
Condition \cref{eq:app-uniform-moment} supplies every mixed raw moment
through order $4d$. Expanding the squared and fourth powers of the
polynomials above uses degrees from $2$ to $2d$ and from $4$ to $4d$,
respectively. Applying \cref{eq:app-partition-moment} entrywise and
finite-dimensional norm inequalities proves
\cref{eq:app-joint-second} and \cref{eq:app-joint-fourth}.

The product in \cref{eq:app-joint-third} has minimum degree three and
maximum degree $3d$, so the same rule proves its $\gO(B^{-2})$ bound.
Finally, the linear terms of the two polynomials are respectively
$D\operatorname{tr}(\mG\bm{\Delta}_i)$ and $D\mG(\bm{\delta}_i-\bm{\Delta}_i \vp)$. 
Their product has expectation
\[
D^2\mathbb E[\operatorname{tr}(\mG\bm{\Delta}_i)G(\bm{\delta}_i-\bm{\Delta}_i \vp)]
=-\frac{D^2\vc}{B}
\]
by \cref{eq:app-rankone-covariance}. All remaining terms have total
degree at least three and at most $2d$, hence expectation $\gO(B^{-2})$.
This proves \cref{eq:app-joint-cov} and completes the lemma.
\end{proof}

The pooled estimator has remainder $\gO((NB)^{-2})$, whereas the uniform
PDA remainder proved here is $\gO((NB^2)^{-1})$. The complete leading
coefficients agree, but equality of estimators, exact finite-worker
unbiasedness, and matching higher-order terms are not asserted.

\section{Fixed-size batches and conditionally unbiased gradients}
\label{app:sampling-variants}

\subsection{Deterministic batch sizes}
\label{app:fixed-size}
Only in this subsection, replace the Poisson count by $\textnormal{K}_i\equiv B$
with $B$ a positive integer, retaining the empirical sums and the
normalization $1/B$ in \cref{eq:pois-Fisher-gradient}. All population
symbols remain unchanged. This alternative sampling scheme is different
from holding the Poisson intensity $B$ fixed while $N$ increases.

The same Gram--Cauchy--Binet expansion as in
\cref{app:det-identity} now yields
\begin{align}
\mathbb E[D_i]
={}&\sum_{k=0}^d\frac{\lambda^{d-k}}{k!}\frac{(B)_k}{B^k}
\int_{\mathcal X^k}
\det\!\left[\vh(x_a)^\top \vh(x_b)\right]_{a,b=1}^k
\prod_{a=1}^k\nu_\vtheta(dx_a),\label{eq:app-fixed-det}\\
D
={}&\sum_{k=0}^d\frac{\lambda^{d-k}}{k!}
\int_{\mathcal X^k}
\det\!\left[\vh(x_a)^\top \vh(x_b)\right]_{a,b=1}^k
\prod_{a=1}^k\nu_\vtheta(dx_a).
\label{eq:app-pop-det-series}
\end{align}
Here $(B)_0=1$, $(B)_k=B(B-1)\cdots(B-k+1)$ for $k\le B$, and
$(B)_k=0$ for $k>B$. Conditional on the count, there are exactly
$\binom Bk=(B)_k/k!$ subsets of size $k$, which proves the first
formula. The second is the integral determinant expansion proved in
\cref{app:det-identity}. Thus the correction factors are generally
different from one. In particular, the Poisson expectation identity
cannot be transferred to a fixed-size batch in general.

For the coupled gradient, independence of the $B$ marks gives
\begin{align}
&\mathbb E[\bm{\Delta}_i\mG(\bm{\Delta}_i \vp-\bm{\delta}_i)]\notag\\
&\quad=\frac1B\int_{\mathcal X}
\bigl[\vh(x)\vh(x)^\top-\mF\bigr]\mG
\left[\bigl(\vh(x)\vh(x)^\top-\mF\bigr)\vp
-\bigl(\vh(x)y(x)-\vg\bigr)\right]\nu_\vtheta(dx).
\label{eq:app-fixed-cross}
\end{align}
Unlike the Poisson formula, the atoms in this covariance are centered.
The finite resolvent proof of \cref{prop:local-npg-bias}
continues to apply: third centered sample-mean moments are $\gO(B^{-2})$
and fourth moments are $\gO(B^{-2})$ under
\cref{eq:bias-moment-assumption}. Therefore
\begin{align}
\mathbb E[\widehat \vp_i]-\vp
={}&\frac1B \mG\int_{\mathcal X}
\bigl[\vh(x)\vh(x)^\top-\mF\bigr]\mG\notag\\
&\quad\times\left[\bigl(\vh(x)\vh(x)^\top-\mF\bigr)\vp
-\bigl(\vh(x)y(x)-\vg\bigr)\right]\nu_\vtheta(dx)
+\gO(B^{-2})\notag\\
={}&\frac1B\left[\vc+\lambda \mG\mF\mG\vp\right]+\gO(B^{-2}).
\label{eq:app-fixed-coupled-bias}
\end{align}
To verify the last equality, use $\mF\vp-\vg=-\lambda \vp$ and expand the
centered product:
\begin{align*}
&\mG\int_{\mathcal X}(\vh\vh^\top-\mF)G
\bigl[(\vh\vh^\top-\mF)\vp-(\vh y-\vg)\bigr]\,d\nu_\vtheta\\
&\qquad=\mG\int_{\mathcal X}\vh\vh^\top \mG(\vh\vh^\top \vp-\vh y)\,d\nu_\vtheta
-\mG\mF\mG(\mF\vp-\vg)
=\vc+\lambda \mG\mF\mG\vp.
\end{align*}
Uniform averaging retains this local coefficient, whereas pooling
$N$ independent fixed-size batches replaces $B$ by $NB$.
The PDA theorem does not give an exact fixed-size determinantal
correction. If $\mF$ remains uniformly nonsingular, the displayed
coupled-coefficient difference tends to zero as $\lambda\downarrow0$;
the results here themselves assume $\lambda>0$.

If a Poisson count is used but the empirical sums are instead divided
by the realized $\textnormal{K}_i$, conditioning on $\textnormal{K}_i$ reintroduces the factorial
corrections in \cref{eq:app-fixed-det}. The event $\textnormal{K}_i=0$ also needs a
separate convention. This explains why the deterministic normalization
$1/B$ in the proposed Poisson estimator is essential.

\subsection{Conditionally unbiased or independently sampled gradients}
\label{app:crossfit}
Return now to the Poisson count model. As an alternative to the shared
sample construction, suppose
\begin{equation}
\mathbb E[\widehat \vg_i\mid\widehat \mF_1,\ldots,\widehat \mF_N]=\vg,
\qquad
\mathbb E[\|\operatorname{adj}(\widehat \mF_i+\lambda \mI)\|
\|\widehat \vg_i\|]<\infty.
\label{eq:app-conditional-gradient}
\end{equation}
An independent unbiased gradient batch is sufficient. This condition is
an alternative sampling assumption, not an assumption used in the
main shared-sample theorems.
Conditioning first on the Fisher matrices and then using
\cref{cor:poisson-adjugate-identity} gives
\[
\mathbb E[D_i\widehat \vp_i]
=\mathbb E[D_i(\widehat \mF_i+\lambda \mI)^{-1}\vg]
=D\mG\vg=D\vp.
\]
Consequently the exact numerator and ratio-of-expectations identities
also hold in this setting.

For the local bias, integrate out the gradient noise first. Expanding
the inverse through cubic Fisher degree with its fourth-order resolvent
remainder, as in \cref{app:local-bias}, gives
\begin{equation}
\mathbb E[\widehat \vp_i]-\vp
=\frac1B \mG\int_{\mathcal X}\vh(x)\vh(x)^\top \mG\vh(x)\vh(x)^\top \vp\,
\nu_\vtheta(dx)+\gO(B^{-2})
\label{eq:app-crossfit-local}
\end{equation}
under $\int\|\vh(x)\|^8\nu_\vtheta(dx)<\infty$ and the displayed
integrability conditions. The second centered Fisher moment supplies
the leading term; the third has expectation $\gO(B^{-2})$, and the
fourth resolvent remainder is bounded by
$\lambda^{-5}\|\vg\|\mathbb E\|\bm{\Delta}_i\|^4$.

Uniform averaging retains \cref{eq:app-crossfit-local}; pooling
replaces $B$ by $NB$. For fixed $N$, conditioning reduces PDA to
the same map with every gradient equal to $\vg$.
The weight calculation of \cref{app:fixed-N-da} now uses
\[
\mathbb E[\operatorname{tr}(\mG\bm{\Delta}_i)(-\mG\bm{\Delta}_i \vp)]
=-\frac1B \mG\int_{\mathcal X}\vh\vh^\top \mG\vh\vh^\top \vp\,d\nu_\vtheta.
\]
Thus
\begin{equation}
\mathbb E[\widehat \vp_{\mathrm{PDA},N}]-\vp
=\frac1{NB}G\int_{\mathcal X}\vh\vh^\top \mG\vh\vh^\top \vp\,d\nu_\vtheta
+\gO_N(B^{-2}).
\label{eq:app-crossfit-fixedN}
\end{equation}
For fixed $B$, the ratio expansion in
\cref{app:finite-N-ratio} instead has coefficient
\[
\frac{\vp\operatorname{Var}(D_1)-
\operatorname{Cov}(D_1(\widehat \mF_1+\lambda \mI)^{-1}\vg,D_1)}{ND^2},
\]
with remainder $\gO_B(N^{-2})$ under the corresponding fourth moments.
Its conditional mean is bounded in norm by $\|g\|/\lambda$.
Applying the strong law to the determinant and inverse-weighted
quantities and then dominated convergence proves convergence of
expectations to $p$. Almost-sure consistency of the actual noisy ratio
additionally uses i.i.d.\ integrable worker pairs, exactly as in the
main-text corollary.

The uniform proof in \cref{app:uniform-da-expansion} applies
to the conditional mean by replacing
$\operatorname{adj}(\mF+\lambda \mI+\bm{\Delta}_i)(\bm{\delta}_i-\bm{\Delta}_i \vp)$
with $-\operatorname{adj}(\mF+\lambda \mI+\bm{\Delta}_i)\bm{\Delta}_i \vp$.
For example, $\int\|\vh(x)\|^{8d}\nu_\vtheta(dx)<\infty$ suffices.
It sharpens \cref{eq:app-crossfit-fixedN} to a uniform remainder
$\gO((NB^2)^{-1})$.

Finally, under deterministic batch size $\textnormal{K}_i\equiv B$ and conditional
unbiasedness, the local expansion is instead
\begin{align}
\mathbb E[\widehat \vp_i]-\vp
&=\frac1B \mG\int_{\mathcal X}(\vh\vh^\top-\mF)G(\vh\vh^\top-\mF)\vp\,d\nu_\vtheta
+\gO(B^{-2})\notag\\
&=\frac1B\left[\mG\int_{\mathcal X}\vh\vh^\top \mG\vh\vh^\top \vp\,d\nu_\vtheta
-\mG\mF\mG\mF\vp\right]+\gO(B^{-2}).
\label{eq:app-crossfit-fixedsize}
\end{align}
The difference from the Poisson coefficient is $\mG\mF\mG\mF\vp$; unlike the
coupled difference in \cref{eq:app-fixed-coupled-bias}, it need not
vanish as $\lambda\downarrow0$ even when $F$ is nonsingular.

\section{Sample-space identities and empty-batch conventions}
\label{app:sample-space}

We verify the implementation identities using the score matrix $\mH_i$
already defined in \cref{sec:poisson-da}. Since
$\widehat \mF_i=B^{-1}\mH_i\mH_i^\top$, direct multiplication by
$\lambda \mI+B^{-1}\mH_i\mH_i^\top$ verifies
\begin{align}
(\lambda \mI+B^{-1}\mH_i\mH_i^\top)^{-1}
=\lambda^{-1}\mI-\frac1{\lambda B}\mH_i
(\lambda \mI_{\textnormal{K}_i}+B^{-1}\mH_i^\top \mH_i)^{-1}\mH_i^\top.
\label{eq:app-woodbury}
\end{align}
Multiplying by $\widehat \vg_i$ proves \cref{woodbury-npg}.
Sylvester's determinant identity similarly yields
\begin{align*}
D_i
&=\lambda^d\det(\mI_d+(\lambda B)^{-1}\mH_i\mH_i^\top)\\
&=\lambda^d\det(\mI_{\textnormal{K}_i}+(\lambda B)^{-1}\mH_i^\top \mH_i)\\
&=\lambda^{d-\textnormal{K}_i}\det(\lambda \mI_{\textnormal{K}_i}+B^{-1}\mH_i^\top \mH_i).
\end{align*}
This proves \cref{eq:sample-space-det} for every realized $\textnormal{K}_i$,
including $\textnormal{K}_i>d$. Factoring out the common $\lambda^d$ gives precisely
$s_i$ and $w_i$ in \cref{eq:reduced-log-det-weight} and
\cref{eq:DA-estimator-practical}; the worker-dependent term
$-\textnormal{K}_i\log\lambda$ must be retained.

When $\textnormal{K}_i=0$, the shared-sample sums are zero, $\widehat \vp_i=0$,
$D_i=\lambda^d$, and $s_i=0$. With the empty determinant convention
$\det(I_0)=1$, the sample-space formulas remain valid. Dropping
zero-count workers would change the stated estimator and its sampling law.

An exact sample-space implementation constructs a $\textnormal{K}_i\times \textnormal{K}_i$
Gram matrix at cost $\gO(d\textnormal{K}_i^2)$ and solves it at cost $\gO(\textnormal{K}_i^3)$;
storing scores and the Gram costs $\gO(d\textnormal{K}_i+\textnormal{K}_i^2)$.
These are algebraic costs excluding score evaluation, and depend on
the realized count. With $\textnormal{K}_i\sim\operatorname{Poisson}(B)$,
\[
\mathbb E \textnormal{K}_i^2=B^2+B,\qquad
\mathbb E \textnormal{K}_i^3=B^3+3B^2+B.
\]
Thus the expected dense linear-algebra work per worker is
$\gO(d(B^2+B)+B^3+3B^2+B)$; communication remains one $d$-vector and
one scalar per worker. These identities establish estimator equivalence
for exact solves. They do not by themselves establish equivalence after
local clipping, inexact solves, or additional nonlinear update rules.

\section{Experimental Details}
\label{app:experimental_details}

\paragraph{Actor training.}
We use Randomized Advantage Transformation (RAT) \citep{rat} as the backbone Woodbury-based NPG algorithm. For the distributed methods involved, i.e., uniform averaging, FedNPG-ADMM, and PDA, each worker computes a local RAT direction, after which the directions are aggregated with the respective method. Following the original RAT design, the aggregated update norm is clipped to ensure training stability. 

\paragraph{Critic training.} The critic is optimized using Adam, with $\beta_1=0.9$, $\beta_2=0.999$, and weight decay$=0$. Because our study focuses on the distributed computation and aggregation of the actor's NPG direction, implementation-wise, we train the critic centrally using the pooled samples. Since this is equivalent to aggregating sample-weighted local critic gradients before applying a single shared Adam update, training behavior remains unaffected.

\paragraph{Network architectures.}
For MuJoCo, we use a two-layer MLP with 256 hidden units per layer, ReLU activations, and no dropout, with around $7 \times 10^4$ parameters. Observations are normalized using running mean and variance statistics and clipped to $[-5,5]$. The Gaussian policy uses a linear mean head and a learned state-independent log-standard-deviation vector, while the value head is linear with PopArt normalization.

For Procgen, we use a compact IMPALA-style ResNet with around $9\times 10^5$ parameters. RGB observations are scaled to $[-1,1]$ and processed by two convolutional stages with 8 and 16 channels. Each stage consists of a $3\times3$ convolution, $3\times3$ max-pooling with stride 2, and two residual blocks containing two $3\times3$ convolutions each. Batch normalization is disabled. The resulting features are flattened and projected to a 256-dimensional ReLU embedding, followed by linear policy and PopArt value heads. 

In both cases, the actor and critic use the same backbone architecture but have separate networks.

\paragraph{Hyperparameters.} The hyperparameters are presented in \cref{tab:hyperparams}. Each worker maintains a dedicated set of 8 environments. For fixed-batch regime, At each rollout, 512 transition steps are collected from each environment. For Poissonized-batch regime, at the beginning of each rollout, independently across $N$ workers and $M$ minibatches, we draw \(\textnormal{K}_{i,j}\sim\operatorname{Poisson}(B)\), \(j=1,\ldots,M\). Worker \(i\) then collects \(T_i:=\sum_{j=1}^M \textnormal{K}_{i,j}\) transitions from its environments. The collected data are then used to perform PPO-like multi-epoch minibatch updates, following the implementation of RAT~\citep{rat}. The actor learning rate is scheduled according to the KL divergence induced by each rollout update: if the KL divergence exceeds the upper threshold, the learning rate is divided by 1.5; if it falls below the lower threshold, the learning rate is multiplied by 1.5.
\begin{table}[h]
    \centering
    \caption{Hyperparameters used in the experiments.}
    \label{tab:hyperparams}
    \small
    \begin{tabular}{lcc}
        \hline
        \textbf{Hyperparameter} & \textbf{MuJoCo} & \textbf{Procgen} \\
        \hline
        Discount factor $\gamma$               & 0.999   & 0.999 \\
        GAE parameter $\lambda_{\mathrm{GAE}}$  & 0.95   & 0.95 \\
        Environments per worker                  & 8      & 8 \\
        (Expected) Rollout steps per environment          & 512    & 512 \\
        Batch size / Poinsson Intensity                            & 512    & 512 \\
        Epochs per rollout                     & 10     & 4 \\
        Number of minibatches                  & 8      & 8 \\ 
        NPG damping                            & 0.1    & 0.5 \\
        Maximum NPG norm                       & 0.25   & 0.25 \\
        Initial actor learning rate            & 0.05   & 0.005 \\
        Critic learning rate                   & 0.001  & 0.0002 \\
        KL upper threshold                     & 0.016  & 0.0025 \\
        KL lower threshold                     & 0.004  & 0.0005 \\
        Number of rollouts                     & 1220   & 1525 \\
        Number of Procgen levels               & N/A     & 10 \\
        \hline
        \multicolumn{3}{l}{\textit{FedNPG-ADMM-specific hyperparameter}} \\
        ADMM penalty $\rho$                    & \multicolumn{2}{c}{0.1} \\
        \hline
    \end{tabular}
\end{table}

\paragraph{Differences between theory and implementation.}
Our analysis assumes i.i.d.\ samples and sample-local gradient signals. In practice, rollout transitions are temporally dependent, and batchwise advantage normalization makes each gradient signal depend on other samples in the batch. We retain these departures because rollout sampling and advantage normalization are standard components of practical deep-RL training. The experiments therefore evaluate PDA under realistic training conditions rather than exactly reproducing the assumptions of the theoretical analysis.

\section{Additional Experimental Results}
\subsection{Ablation of sampling schemes}
\label{app:pois-ablation}
\begin{figure*}[h]
    \centering
    \includegraphics[width=1\textwidth]{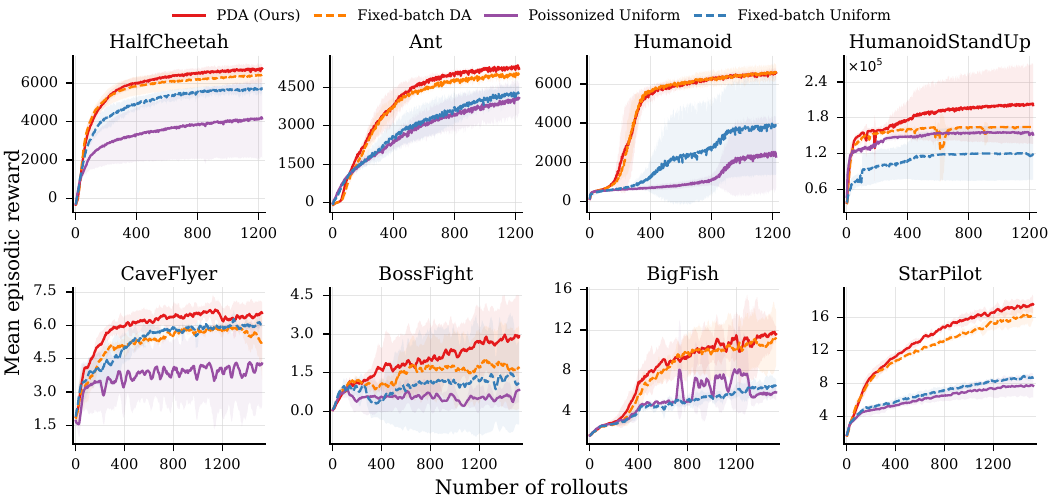}
    \caption{
        Training returns of determinantal averaging and uniform averaging with fixed-size versus Poissonized sample size across eight tasks, over 3 seeds.
    }
    \label{fig:poisson-ablation}
\end{figure*}

\cref{fig:poisson-ablation} compares determinantal and uniform averaging with fixed-size and Poissonized sample sizes while holding the remaining training settings fixed.

\subsection{Measured wall-clock time and memory on a single GPU}
\label{app:wall-clock-time-memory}
\begin{figure*}[h]
    \centering
    \includegraphics[width=1\textwidth]{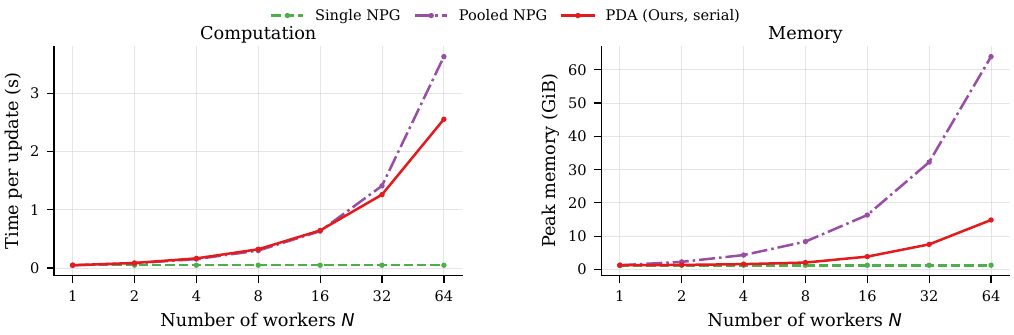}
    \caption{Measured wall-clock time and peak GPU memory per update on a single GPU for Single NPG, Pooled NPG, and serial PDA on StarPilot with expected local batch size $B = 512$ and $P = 938{,}719$ policy parameters.}
    \label{fig:wallclock}
\end{figure*}
To complement the analytical estimates in \cref{fig:rat-complexity}, \cref{fig:wallclock} reports the measured time and peak memory per update for Single NPG, Pooled NPG, and serial PDA on a single Nvidia H200 with expected $B = 512$, for StarPilot. The time of serial PDA grows linearly in $N$, as it solves $N$ local problems in sequence. Pooled NPG closely tracks serial PDA for small $N$, where costs linear in the number of samples dominate and the larger Gram system is absorbed by GPU parallelism, but grows faster at large $N$ as its quadratic cost takes over. Memory separates the methods more clearly. Pooled NPG grows linearly in $N$ because it stores all $NB$ score vectors at once, whereas serial PDA remains far below it across the full range. The residual growth of serial PDA does not come from the local sample-space solve, whose workspace is independent of $N$. It comes from the surrounding single-device training pipeline, which keeps the rollout observations of all $N$ simulated workers resident on the GPU and evaluates the post-update KL divergence over the full batch. In a genuinely distributed deployment, each worker would hold only its own $B$ samples, and this storage would not accumulate on any single device.

With a single GPU, we do not measure parallel PDA directly, but its per-worker cost follows from the $N = 1$ case. Each worker solves one local problem of expected size $B$, so its compute and memory match Single NPG, up to waiting for the worker with the largest realized Poisson batch in each synchronous step. Communication has the same structure as synchronous data-parallel SGD: each worker contributes one parameter-sized vector and one scalar to an all-reduce, so PDA can reuse standard collective implementations and should inherit their communication behaviour.

\subsection{Replot main experimental results against the number of environment steps}
\begin{figure*}[h]
    \centering
    \includegraphics[width=1\textwidth]{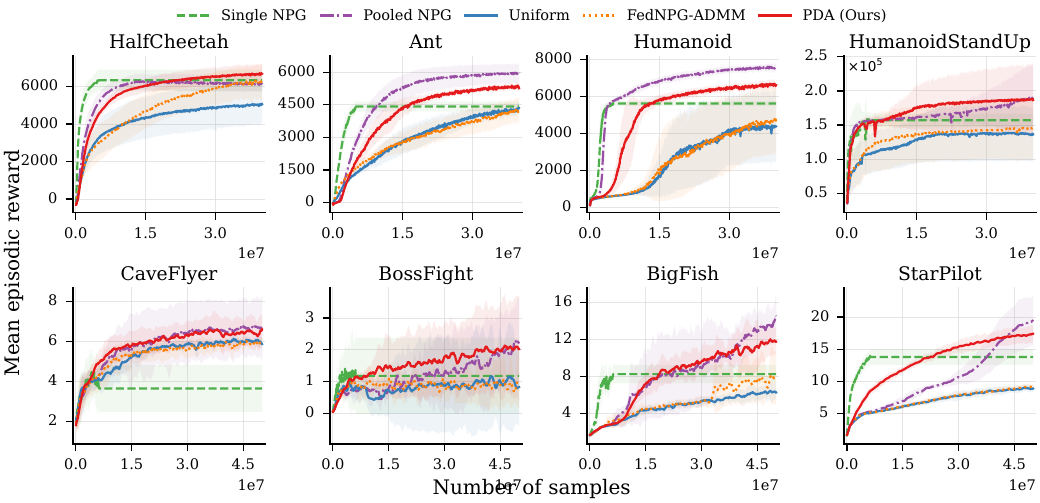}
    \caption{Same results as \cref{fig:det_plain_performance}, replotted against the total number of environment steps. For visual comparison, Single NPG's final performance is extended horizontally over the remaining range.}
    \label{fig:det_plain_performance_x_axis_samples}
\end{figure*}

\cref{fig:det_plain_performance_x_axis_samples} shows the same results as \cref{fig:det_plain_performance} replotted against the total number of environment steps. Note that the faster learning of Single NPG than the rest of the estimators comes from more frequent updates.

\section{The bias–variance trade-off of PDA}
In \cref{fig:bias-variance}, we generally observe higher variance of PDA than uniform averaging. In this section, we analyze what causes PDA's higher variance, and how the lower bias of PDA potentially leads to better performance than uniform averaging despite its higher variance.

\subsection{Source of PDA's variance}
\label{app:variance-source}

To see how the determinant weights produce the higher variance of PDA, consider what happens if the PDA weights are randomly reassigned to the local directions instead of each staying with its own worker. This permuted estimator has exactly the same weights as PDA, and hence the same weight variability. However, as shown below, it has the same expected value as uniform averaging. Using it as an intermediate estimator splits the variance gap between PDA and uniform averaging into two parts with distinct interpretations.

Let $w_i = D_i/\sum_j D_j$ be the PDA weights and let $\sigma$ be a uniformly random permutation of the $N$ workers, independent of the data. Define
\[
\hat\vp_{\mathrm{perm}} = \sum_i w_{\sigma(i)}\,\hat\vp_i .
\]
For fixed batches, each worker receives each weight with probability $1/N$, so $\mathbb{E}_\sigma[w_{\sigma(i)}] = 1/N$ and $\mathbb{E}_\sigma[\hat\vp_{\mathrm{perm}}] = \hat\vp_{\mathrm{avg}}$. Hence $\mathbb{E}[\hat\vp_{\mathrm{perm}}] = \mathbb{E}[\hat\vp_{\mathrm{avg}}]$, since randomly assigned weights shift nothing on average. The variance gap splits accordingly as
\[
\operatorname{Var}(\hat\vp_{\mathrm{PDA}}) - \operatorname{Var}(\hat\vp_{\mathrm{avg}})
= \underbrace{\operatorname{Var}(\hat\vp_{\mathrm{perm}}) - \operatorname{Var}(\hat\vp_{\mathrm{avg}})}_{\text{weight dispersion}}
\;+\; \underbrace{\operatorname{Var}(\hat\vp_{\mathrm{PDA}}) - \operatorname{Var}(\hat\vp_{\mathrm{perm}})}_{\text{pairing}} .
\]

There are two main observations. First, weight dispersion is nonnegative. Since the weights sum to one, $\hat\vp_{\mathrm{perm}} - \hat\vp_{\mathrm{avg}} = \sum_i (w_{\sigma(i)} - \tfrac1N)(\hat\vp_i - \hat\vp_{\mathrm{avg}})$. Averaging over random permutations, and using $\sum_j(w_j - \tfrac1N) = 0$ and $\sum_i(\hat\vp_i - \hat\vp_{\mathrm{avg}}) = 0$, gives the exact identity, for any $N>1$ and $B$,
\[
\operatorname{Var}(\hat\vp_{\mathrm{perm}}) - \operatorname{Var}(\hat\vp_{\mathrm{avg}})
= \mathbb{E}\!\left[\frac{1}{N-1}\sum_j\Big(w_j - \frac1N\Big)^2 \sum_i \big\|\hat\vp_i - \hat\vp_{\mathrm{avg}}\big\|^2\right] \;\ge\; 0 .
\]
This term is the product of how unequal the weights are and how much the local directions differ. It vanishes only if the weights are uniform or all local directions coincide. 

Second, pairing can have either sign. Write PDA as uniform averaging plus a correction, $\hat\vp_{\mathrm{PDA}} = \hat\vp_{\mathrm{avg}} + \bm C$ with $\bm C = \sum_i (w_i - \tfrac1N)(\hat\vp_i - \hat\vp_{\mathrm{avg}})$, and likewise $\hat\vp_{\mathrm{perm}} = \hat\vp_{\mathrm{avg}} + \bm C_\sigma$. The correction leans the average towards the workers with above-average weight. Since $\mathbb{E}_\sigma[\bm C_\sigma] = 0$ for every batch, $\bm C_\sigma$ is uncorrelated with $\hat\vp_{\mathrm{avg}}$, and
\[
\operatorname{Var}(\hat\vp_{\mathrm{PDA}}) - \operatorname{Var}(\hat\vp_{\mathrm{perm}})
= \big[\operatorname{Var}(\bm C) - \operatorname{Var}(\bm C_\sigma)\big] \;+\; 2\operatorname{tr}\operatorname{Cov}\big(\hat\vp_{\mathrm{avg}},\, \bm C\big).
\]
The first term compares the size of PDA's correction with that of a randomly assigned one. The second term asks whether the correction cancels or reinforces the uniform average's own fluctuation about its mean. Both terms therefore depend on the same question: whether large determinants accompany directions that fluctuate less about their mean, or directions that deviate from the consensus.

\begin{figure*}[h]
    \centering
    \includegraphics[width=0.9\textwidth]{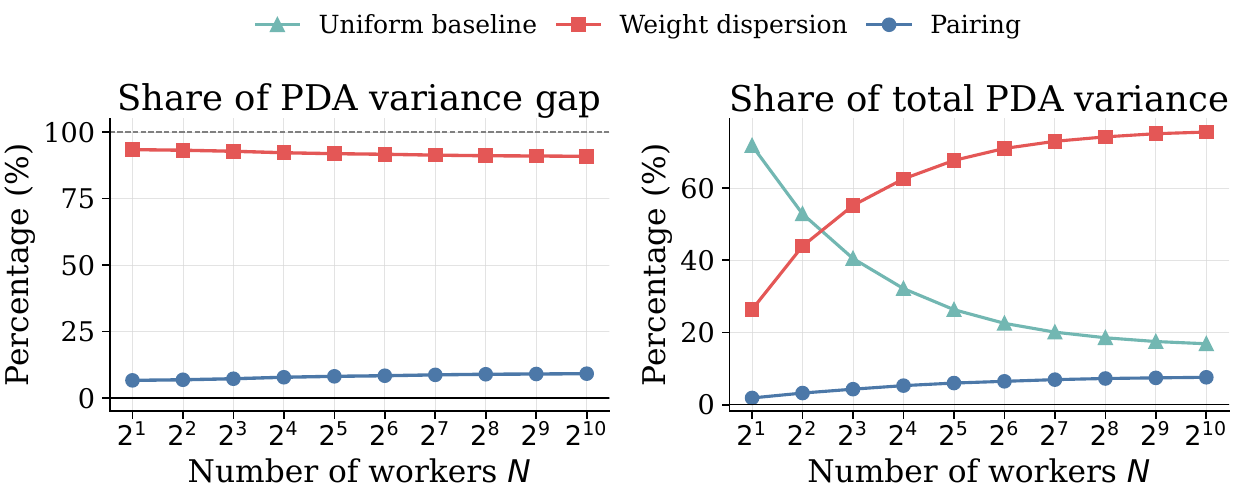}
    \caption{Decomposition of PDA's variance in the setting of \cref{fig:bias-variance-varying-N} ($B = 512$). Left: shares of the variance gap $\operatorname{Var}(\hat\vp_{\mathrm{PDA}}) - \operatorname{Var}(\hat\vp_{\mathrm{avg}})$ due to weight dispersion and pairing. Right: shares of PDA's total variance due to the uniform-averaging baseline $\operatorname{Var}(\hat\vp_{\mathrm{avg}})$, weight dispersion and pairing.}
    \label{fig:variance-attribution}
\end{figure*}

We compute both components in the setting of \cref{fig:bias-variance-varying-N}, shown in \cref{fig:variance-attribution}. Weight dispersion accounts for around 90\% of the variance gap between PDA and uniform averaging at every $N$, while pairing accounts for the remaining 10\% and is positive. As a share of PDA's total variance, the uniform-averaging baseline falls from around 70\% at $N = 2$ to around 20\% at $N = 2^{10}$, while weight dispersion rises from 20\% to 70\% approximately.

These results show that the determinant weights produce PDA's bias correction and its extra variance through different properties. The bias correction comes entirely from pairing, i.e., from the correlation between each weight and its own direction, and in this setting pairing contributes only a small part of the extra variance. Most of the extra variance is the generic cost of unequal weights.

\subsection{Why lower bias can outweigh higher variance in the expected return}
\label{app:bias-variance-return}

Recall in \cref{sec:experimental-results}, we observed that uniform averaging generally has lower variance but higher bias than PDA (\cref{fig:bias-variance}), yet PDA consistently outperforms it in training (\cref{fig:det_plain_performance}). A controlled comparison points the same way. Uniform averaging and Single NPG have the same leading bias $\vc/B$ (\cref{cor:uniform-bias}), while uniform averaging has roughly $N$ times lower variance, yet it improves on Single NPG in only a few tasks. Reducing variance at fixed bias yields little, whereas reducing bias yields consistent gains.

To understand this, we investigate how the bias interacts with the return in a single step. Let $J$ have an $L$-Lipschitz gradient, fix a step size $\alpha > 0$, and compute $\hat\vp_{\mathrm{PDA}}$ and $\hat\vp_{\mathrm{avg}}$ from the same fresh Poisson batches at $\vtheta$. Let $\vv := \hat\vp_{\mathrm{PDA}} - \hat\vp_{\mathrm{avg}}$. Integrating $\nabla J$ along the segment between the two updated parameters and using the Lipschitz property gives
\[
\Big|\,\mathbb{E}\big[J(\vtheta + \alpha\hat\vp_{\mathrm{PDA}}) - J(\vtheta + \alpha\hat\vp_{\mathrm{avg}})\big] - \alpha\,\nabla J(\vtheta + \alpha\vp)^\top\,\mathbb{E}[\vv]\,\Big|
\;\le\; \frac{L\alpha^2}{2}\,\mathbb{E}\Big[\big(\|\hat\vp_{\mathrm{avg}} - \vp\| + \|\hat\vp_{\mathrm{PDA}} - \vp\|\big)\,\|\vv\|\Big].
\]
The first-order term involves only the difference in means, i.e., in bias. The fluctuations of the estimators enter only through the remainder, which is second order in $\alpha$. To see why bias and variance enter differently, expand the return of an update around the population update $\vtheta + \alpha\vp$:
\[
\mathbb{E}J(\vtheta + \alpha\hat\vp) \approx J(\vtheta + \alpha\vp) + \alpha\,\nabla J(\vtheta + \alpha\vp)^\top\big(\mathbb{E}\hat\vp - \vp\big) + \frac{\alpha^2}{2}\,\mathbb{E}\big[(\hat\vp - \vp)^\top\nabla^2 J(\vtheta + \alpha\vp)\,(\hat\vp - \vp)\big].
\]
The first-order term is linear in $\hat\vp$ and evaluated at a deterministic point, so zero-mean fluctuations cancel in it exactly and only the bias $\mathbb{E}\hat\vp - \vp$ remains. The variance enters only through the curvature term, at order $\alpha^2$. In the difference between the two estimators, the first-order term is $\alpha\,\nabla J(\vtheta + \alpha\vp)^\top\mathbb{E}[\vv]$, where $\mathbb{E}[\vv]$ is the difference of their biases, and all remaining contributions, including those of the fluctuations, are bounded by the second-order term on the right-hand side.

By \cref{thm:joint-da-leading-bias} and \cref{cor:uniform-bias}, $\mathbb{E}[\vv] = -\frac{N-1}{NB}\vc + O_N(B^{-2})$. Moreover, $\mathbb{E}\|\vv\|^2 = O_N(B^{-2})$ under the moment condition~\cref{eq:bias-moment-assumption}. Indeed, $\vv = \sum_i (w_i - \frac1N)(\hat\vp_i - \vp)$; since $|\log D_i - \log D| \le \frac{\sqrt d}{\lambda}\|\Delta_i\|_F$ and the softmax is Lipschitz, $|w_i - \frac1N| \le \frac{\sqrt d}{\lambda}\max_j\|\Delta_j\|_F$, and both factors are $O(B^{-1/2})$ in $L^4$ by \cref{eq:app-fourth}. Hence the remainder is $O_N(B^{-3/2})$, and
\begin{equation}
\lim_{B\to\infty}\frac{B}{\alpha}\,\mathbb{E}\big[J(\vtheta + \alpha\hat\vp_{\mathrm{PDA}}) - J(\vtheta + \alpha\hat\vp_{\mathrm{avg}})\big]
= -\frac{N-1}{N}\,\nabla J(\vtheta + \alpha\vp)^\top\vc .
\label{eq:JTc}
\end{equation}
At large $B$, the effect of PDA's larger variance on the expected return is therefore of higher order, and the leading-order comparison is determined by the bias.

\cref{eq:JTc} implies that, at large $B$, PDA has the higher expected one-step return when uniform averaging's bias opposes the ascent direction, $\nabla J(\vtheta + \alpha\vp)^\top\vc < 0$. When the bias is aligned with ascent, uniform averaging can have the higher one-step return. Since PDA's leading bias $\vc/(NB)$ has the same direction as uniform averaging's $\vc/B$ but is $N$ times smaller, PDA attenuates the effect of the bias in either direction, following the intended NPG direction more faithfully.

\begin{figure*}[h]
    \centering
    \begin{subfigure}[b]{0.8\textwidth}
        \centering
        \includegraphics[width=\textwidth]{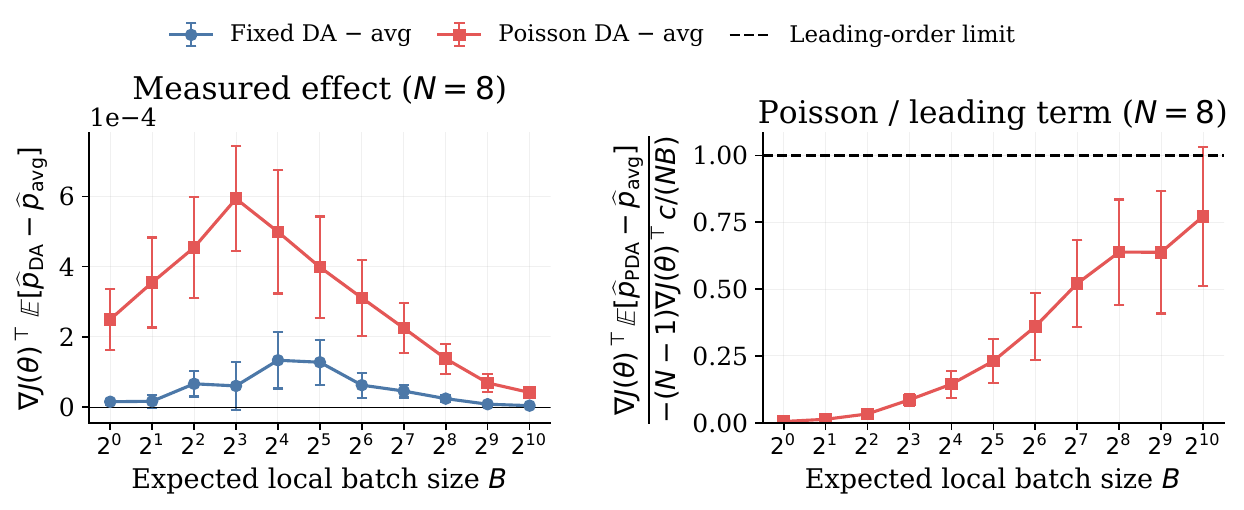}
        \caption{$B\in\{2^0,\ldots,2^{10}\}$, $N=8$}
        \label{fig:return-effect-varying-B}
    \end{subfigure}
    \vfill
    \begin{subfigure}[b]{0.8\textwidth}
        \centering
        \includegraphics[width=\textwidth]{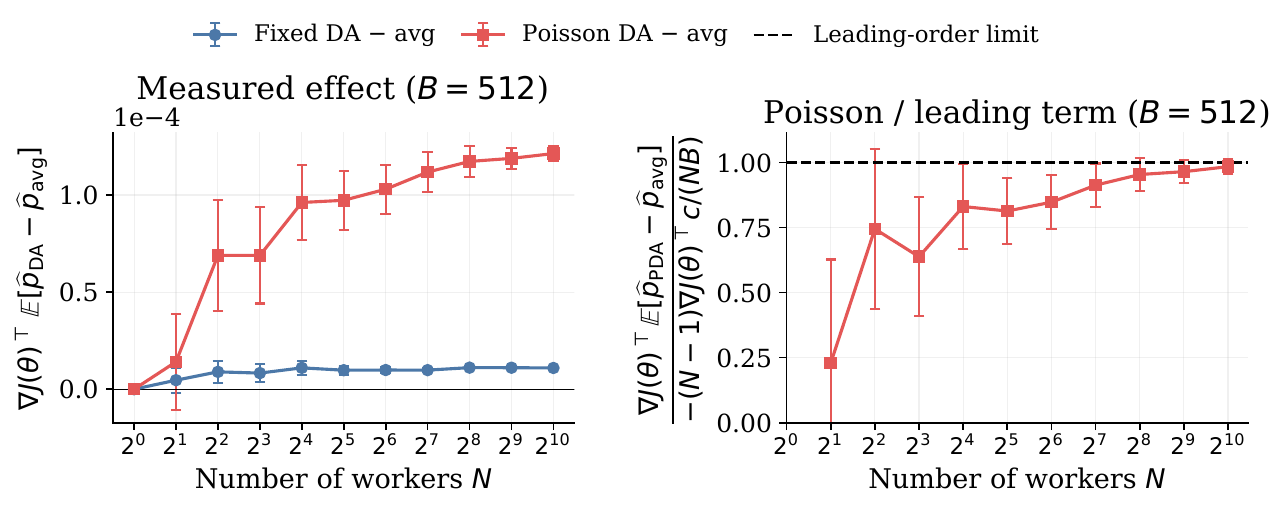}
        \caption{$B=512$, $N\in\{2^0,\ldots,2^{10}\}$}
        \label{fig:return-effect-varying-N}
    \end{subfigure}
    \caption{First-order effect of determinant weighting on the one-step return, relative to uniform averaging, at the StarPilot checkpoint of \cref{fig:bias-variance}. In each row, the left panel shows $\nabla J(\vtheta)^\top\mathbb{E}[\hat\vp_{\mathrm{DA}} - \hat\vp_{\mathrm{avg}}]$, with $\nabla J(\vtheta)$ the estimated policy gradient, for fixed-size (blue) and Poisson (red) sampling. The right panel divides the Poisson result by its leading-order prediction $-\frac{N-1}{NB}\nabla J(\vtheta)^\top\vc$; the dashed line marks exact agreement, and the ratio is undefined at $N = 1$. Error bars denote 95\% confidence intervals.}
    \label{fig:return-effect}
\end{figure*}

In \cref{fig:return-effect}, we verify the sign condition at the StarPilot checkpoint used in \cref{fig:bias-variance}. At this checkpoint, the estimated $\nabla J(\vtheta)^\top\vc$ is negative ($\approx -0.063$, $95\%$ CI $[-0.075, -0.052]$), so the sign condition holds. Using $\nabla J(\vtheta)$ as the first-order approximation of $\nabla J(\vtheta + \alpha\vp)$, we then measure the first-order return effect $\nabla J(\vtheta)^\top\mathbb{E}[\hat\vp_{\mathrm{DA}} - \hat\vp_{\mathrm{avg}}]$ on the same batches. With Poisson sampling, the effect is positive at every $N>1$ and $B$ tested. Relative to its leading-order prediction $-\frac{N-1}{NB}\nabla J(\vtheta)^\top\vc$, it is smaller at small $N$ and small $B$, and it approaches the prediction as either grows: at $B = 512$ it reaches about 64\% of the prediction at $N = 8$, 83\% at $N = 16$, and nearly 100\% at $N = 2^{10}$. With fixed-size batches, determinant weighting yields an effect about ten times smaller, indicating that the correction relies on Poissonization.

The one-step analysis shows that, to leading order, the return difference between PDA and uniform averaging is determined by their difference in bias rather than in variance, with a sign set by the alignment of uniform averaging's bias with the ascent direction. This provides a mechanism by which PDA's lower bias can outweigh its higher variance.

\section{Same-batch distance between PDA and the pooled estimator}
\label{app:pooled-gap}

\cref{thm:joint-da-leading-bias} compares PDA with the pooled estimator in expectation. This section examines how closely the distributed estimators approximate the pooled estimator computed from the same samples, both on a single batch and in expectation. We first give a finite-sample bound that applies to any aggregated direction, and then evaluate the gap empirically in the setting of \cref{fig:bias-variance}.

\subsection{A finite-sample bound}
\label{app:pooled-gap-bound}

Let $\vq$ be any aggregated direction computed from the same $N$ local batches as the pooled estimator, such as $\hat\vp_{\mathrm{PDA}}$ or $\hat\vp_{\mathrm{avg}}$. Each local direction solves its own damped system, and the pooled direction solves the averaged one:
\[
(\hat\mF_i + \lambda\mI)\,\hat\vp_i = \hat\vg_i \quad (i = 1,\dots,N),
\qquad
(\lambda\mI + \bar\mF)\,\hat\vp_{\mathrm{pool}} = \bar\vg,
\]
where $\bar\mF = \frac1N\sum_i \hat\mF_i$ and $\bar\vg = \frac1N\sum_i \hat\vg_i$ are the pooled Fisher and gradient.

Define the pooled residual of $\vq$,
\[
\vr_{\vq} := (\lambda\mI + \bar\mF)\,\vq - \bar\vg ,
\]
which measures how far $\vq$ is from solving the pooled system and vanishes exactly at $\vq = \hat\vp_{\mathrm{pool}}$. Subtracting the pooled equation gives
\begin{equation}
\vr_{\vq} = (\lambda\mI + \bar\mF)\,\big(\vq - \hat\vp_{\mathrm{pool}}\big),
\label{eq:pooled-residual-gap}
\end{equation}
so the residual is the gap to the pooled estimator, seen through the matrix $\lambda\mI + \bar\mF$.

Using $\lambda\mI + \bar\mF = \frac1N\sum_i(\hat\mF_i + \lambda\mI)$ and, by the local systems, $\bar\vg = \frac1N\sum_i(\hat\mF_i + \lambda\mI)\hat\vp_i$,
\begin{equation}
\vr_{\vq} = \frac1N\sum_{i=1}^N (\hat\mF_i + \lambda\mI)\,\big(\vq - \hat\vp_i\big).
\label{eq:pooled-residual-local}
\end{equation}
Since $(\hat\mF_i + \lambda\mI)(\vq - \hat\vp_i) = (\hat\mF_i + \lambda\mI)\vq - \hat\vg_i$ is the residual of $\vq$ in worker $i$'s local system, \cref{eq:pooled-residual-local} shows that the pooled residual is the average of the local residuals. It can be computed with local Fisher--vector products, $\hat\mF_i\vu = \frac1B\mH_i(\mH_i^\top\vu)$, and one all-reduce, without forming or solving the pooled system.

By \cref{eq:pooled-residual-gap}, $\vq - \hat\vp_{\mathrm{pool}} = (\lambda\mI + \bar\mF)^{-1}\vr_{\vq}$. Since $\bar\mF$ is symmetric positive semidefinite, the eigenvalues of $\lambda\mI + \bar\mF$ lie in $[\lambda,\, \lambda + \|\bar\mF\|]$, so for any vector $\vu$, $\|\vu\|/(\lambda + \|\bar\mF\|) \le \|(\lambda\mI + \bar\mF)^{-1}\vu\| \le \|\vu\|/\lambda$. Applying this with $\vu = \vr_{\vq}$ gives, on every batch,
\begin{equation}
\frac{\|\vr_{\vq}\|}{\lambda + \|\bar\mF\|} \;\le\; \big\|\vq - \hat\vp_{\mathrm{pool}}\big\| \;\le\; \frac{\|\vr_{\vq}\|}{\lambda}.
\label{eq:pooled-gap-batch-bound}
\end{equation}
Squaring \cref{eq:pooled-gap-batch-bound} and taking expectations yields
\begin{equation}
\mathbb{E}\!\left[\frac{\|\vr_{\vq}\|^2}{(\lambda + \|\bar\mF\|)^2}\right]
\;\le\;
\mathbb{E}\big\|\vq - \hat\vp_{\mathrm{pool}}\big\|^2
\;\le\;
\frac{1}{\lambda^2}\,\mathbb{E}\|\vr_{\vq}\|^2 .
\label{eq:pooled-gap-expected-bound}
\end{equation}
The bound holds exactly on every batch, for any $d$, $N$ and $B$, and its upper and lower sides differ by at most the condition number $(\lambda + \|\bar\mF\|)/\lambda$ of the damped pooled Fisher.

Since \cref{eq:pooled-gap-expected-bound} holds for any aggregated direction, it does not by itself show whether PDA is closer to the pooled estimator than uniform averaging is. For the systematic part, the comparison follows from the bias analysis: by \cref{thm:joint-da-leading-bias}, $\mathbb{E}[\hat\vp_{\mathrm{PDA}}] - \mathbb{E}[\hat\vp_{\mathrm{pool}}] = O_N(B^{-2})$, whereas by \cref{cor:pooled-bias} and \cref{cor:uniform-bias}, $\mathbb{E}[\hat\vp_{\mathrm{avg}}] - \mathbb{E}[\hat\vp_{\mathrm{pool}}] = (1 - \frac1N)\,\vc/B + O(B^{-2})$, which does not vanish as $N$ grows. For the total gap, we evaluate it directly.

\subsection{Empirical evaluation}
\label{app:pooled-gap-empirical}

\begin{figure*}[h]
    \centering
    \begin{subfigure}[b]{\textwidth}
        \centering
        \includegraphics[width=\textwidth]{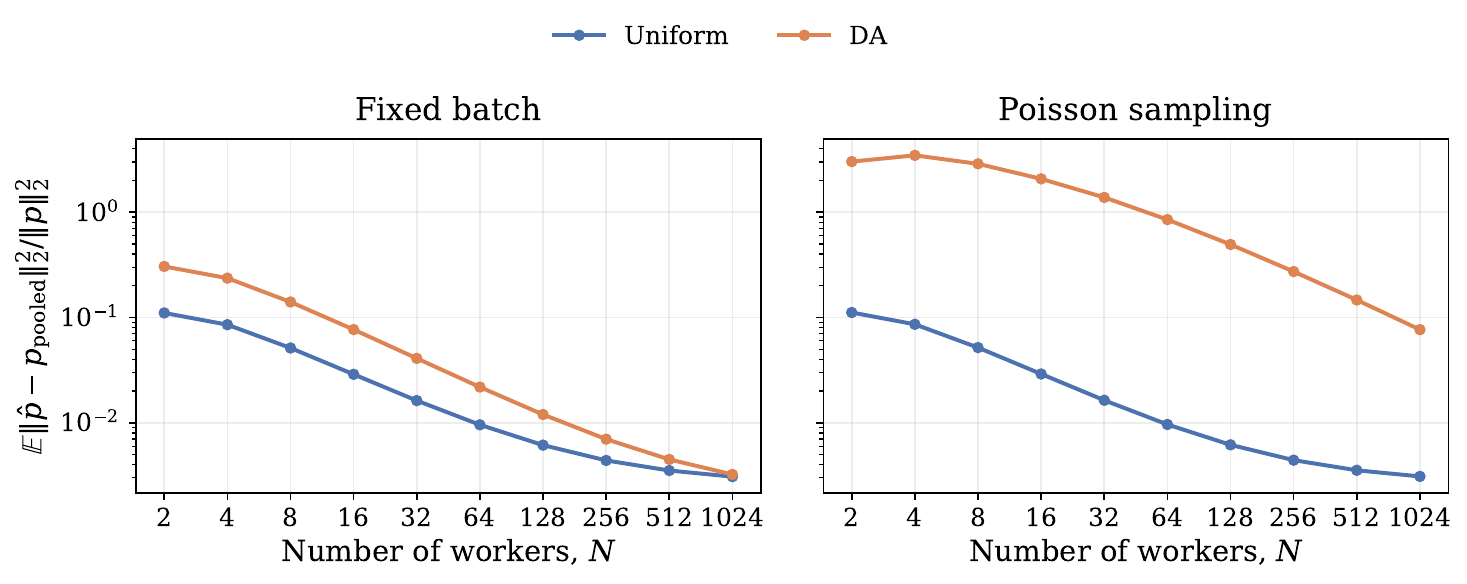}
        \caption{Expected squared gap $\mathbb{E}\|\vq - \hat\vp_{\mathrm{pool}}\|^2/\|\vp\|^2$.}
        \label{fig:pooled-gap-total}
    \end{subfigure}
    \vfill
    \begin{subfigure}[b]{\textwidth}
        \centering
        \includegraphics[width=\textwidth]{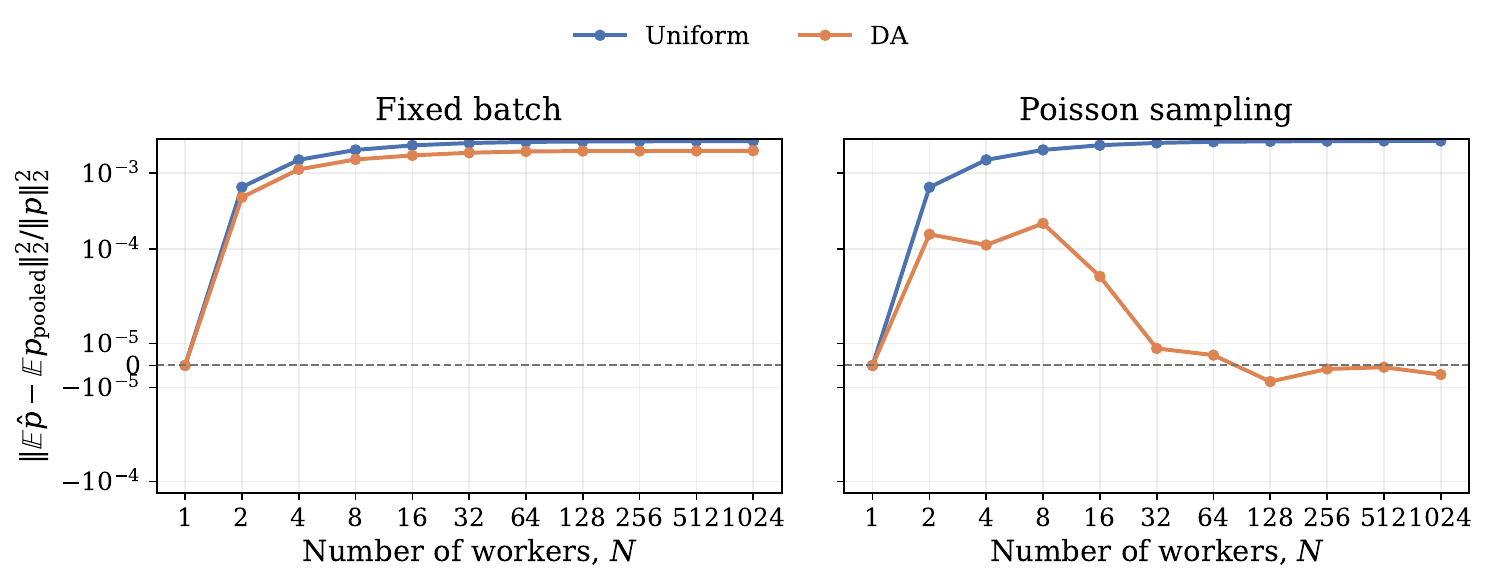}
        \caption{Systematic gap $\|\mathbb{E}[\vq - \hat\vp_{\mathrm{pool}}]\|^2/\|\vp\|^2$, estimated by cross-fitting.}
        \label{fig:pooled-gap-systematic}
    \end{subfigure}
    \caption{Gap between each distributed estimator $\vq$ and the pooled estimator computed from the same samples, as the number of workers $N$ increases at $B = 512$, for uniform averaging and determinant weighting under fixed-size (left) and Poisson (right) sampling. In (b), cross-fitting removes the positive Monte Carlo variance term; small negative values reflect Monte Carlo fluctuation around zero.}
    \label{fig:pooled-gap}
\end{figure*}

In the same setting as \cref{fig:bias-variance} ($B = 512$), we compute the pooled estimator exactly on the same batches as the distributed estimators, for uniform averaging and determinant averaging under both fixed-size and Poisson sampling (\cref{fig:pooled-gap}). For each aggregation rule $\vq$, the expected squared gap to the pooled estimator decomposes into a systematic and a fluctuating part:
\[
\mathbb{E}\big\|\vq - \hat\vp_{\mathrm{pool}}\big\|^2 = \big\|\mathbb{E}[\vq - \hat\vp_{\mathrm{pool}}]\big\|^2 + \mathbb{E}\big\|(\vq - \hat\vp_{\mathrm{pool}}) - \mathbb{E}[\vq - \hat\vp_{\mathrm{pool}}]\big\|^2 .
\]
A Monte Carlo mean plugged into a squared norm is inflated by the Monte Carlo variance. We therefore estimate the systematic part by cross-fitting: splitting the $R = 8000$ repetitions into two independent halves with means $\bar\vu^{(1)}$ and $\bar\vu^{(2)}$ of $\vq - \hat\vp_{\mathrm{pool}}$, the inner product $\langle\bar\vu^{(1)}, \bar\vu^{(2)}\rangle$ is an unbiased estimate of $\|\mathbb{E}[\vq - \hat\vp_{\mathrm{pool}}]\|^2$. Both quantities are reported relative to $\|\vp\|^2$.

In expectation, PDA matches the pooled estimator far more closely than uniform averaging does (\cref{fig:pooled-gap-systematic}). Uniform averaging's systematic gap grows with $N$ and then levels off, consistent with its leading term $(1 - \frac1N)\vc/B$. PDA's systematic gap is smaller at every $N$, decreases as $N$ grows, and becomes negligible for larger $N$. This matching requires both determinant weighting and Poissonization. With fixed-size batches, determinant weighting leaves a systematic gap that also levels off, only slightly below uniform averaging's.

On a single batch, PDA deviates more from the pooled estimator than uniform averaging does, because of its larger fluctuation, although this gap also decreases with $N$ (\cref{fig:pooled-gap-total}). This is consistent with the variance decomposition of \cref{app:variance-source} that PDA's additional fluctuation comes mainly from the dispersion of its weights.

\section{Accuracy of the leading-order bias at the experimental scale}
\label{app:leading-order-accuracy}

\cref{thm:joint-da-leading-bias} is an expansion as $B\to\infty$ at fixed $d$, and its remainder constants depend on $d$ and $\lambda$. This section examines how accurately the leading terms describe the actual biases in the setting of \cref{fig:bias-variance}, where $d \approx 9.4\times10^5$ greatly exceeds $B$.

We use the StarPilot checkpoint and damping $\lambda = 0.5$ of \cref{fig:bias-variance}. Local batches are drawn with replacement from a fixed reference population of $m = 12{,}800$ transitions, so that this empirical distribution is the population. Writing $\mH = [\vh_1,\dots,\vh_m] \in \mathbb{R}^{d\times m}$, $\vy = (y_1,\dots,y_m)^\top$ and $\mK = \mH^\top \mH$, the population quantities are computed exactly with $m\times m$ linear algebra:
\[
\vp = \mH\,(\mK + m\lambda \mI_m)^{-1} \vy,
\qquad
\mG \vh_j = m\,\mH\,(\mK + m\lambda \mI_m)^{-1} \ve_j,
\qquad
\vh_j^\top \mG \vh_j = m\,\big[\mK (\mK + m\lambda \mI_m)^{-1}\big]_{jj},
\]
\[
\vc = -\frac1m \sum_{j=1}^m \big(\vh_j^\top \mG \vh_j\big)\,(\mG \vh_j)\,\big(y_j - \vh_j^\top \vp\big).
\]

\begin{figure*}[h]
    \centering
    \includegraphics[width=1\textwidth]{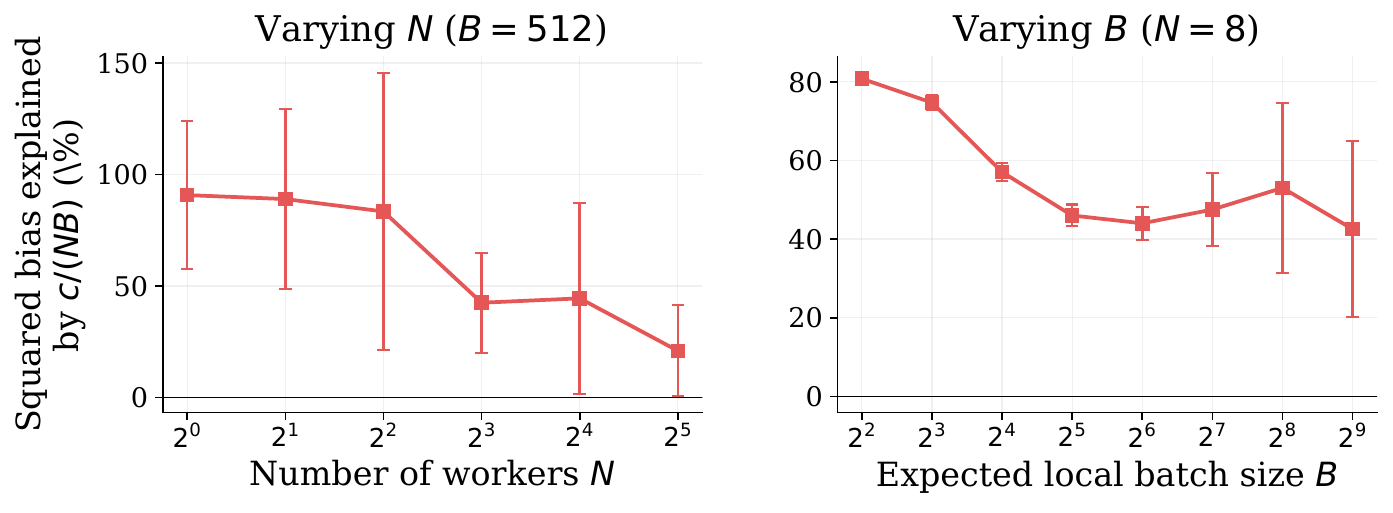}
    \caption{Percentage of PDA's squared bias explained by the leading-order term $\vc/(NB)$, estimated by cross-fitting, in the setting of \cref{fig:bias-variance}. Left: varying $N$ at $B = 512$. Right: varying $B$ at $N = 8$. Error bars denote 95\% confidence intervals. Statistically unresolved estimates are omitted. At $B \in \{1, 2\}$, the share is large and negative and is omitted for readability.}
    \label{fig:leading-bias-share}
\end{figure*}

We measure the share of PDA's squared bias explained by the leading term,
\[
S(N,B) = 1 - \frac{\big\|\mathbb{E}\widehat \vp_{\mathrm{PDA}} - \vp - \vc/(NB)\big\|^2}{\big\|\mathbb{E}\widehat \vp_{\mathrm{PDA}} - \vp\big\|^2},
\]
which equals one when the leading term describes the bias exactly. For $N = 1$, PDA reduces to the local estimator, so $S(1,B)$ measures the accuracy of \cref{prop:local-npg-bias}. Due to the Monte Carlo noise we estimate both squared norms by cross-fitting. Estimates whose $95\%$ confidence interval contains zero are omitted as unresolved. The results are shown in \cref{fig:leading-bias-share}. Points at which the cross-fitted squared bias $95\%$ confidence interval contains zero are omitted, since the ratio is then undefined. At $B \in \{1, 2\}$, the estimated share is large and negative, meaning that subtracting the leading term increases the error, and these points are omitted for readability.

For a single worker at $B = 512$, $\vc/B$ accounts for about 90\% of the squared bias (\cref{fig:leading-bias-share}, left). The local bias is therefore well described at this scale, and so is the bias floor of uniform averaging, $\mathbb{E}\widehat \vp_{\mathrm{avg}} - \vp = \vc/B + O(B^{-2})$ for every $N$ (\cref{cor:uniform-bias}). The same holds for PDA with $N = 2$.

However, for larger $N$, the share decreases, to roughly 40--45\% at $N = 8$ and $16$ and about 20\% at $N = 32$. At $N = 8$, it stays between roughly 40\% and 60\% for $B \in [32, 512]$ (\cref{fig:leading-bias-share}, right), and it is higher only at very small $B$. Higher-order terms are therefore comparable to the leading term in the setting of \cref{fig:bias-variance}, and the $1/(NB)$ rate of \cref{thm:joint-da-leading-bias} is not reached at these batch sizes. 

Nevertheless, the qualitative predictions of the analysis hold in this setting.
\begin{itemize}
    \item PDA's bias decreases with both $N$ and $B$, whereas uniform averaging's levels off as $N$ grows (\cref{fig:bias-variance}), consistent with \cref{cor:many-worker-consistency}, which holds for any $B$.
    \item On the same batches, the systematic gap between PDA and the pooled estimator is consistently much smaller than uniform averaging's, and becomes negligible for larger $N$ (\cref{fig:pooled-gap-systematic}). So the conclusion of \cref{thm:joint-da-leading-bias} that PDA's expected update matches the pooled estimator's holds even though the leading term alone does not describe PDA’s bias accurately.
    \item The correction points in a direction that improves the return. With $\nabla J$ the estimated policy gradient, $\nabla J^\top\vc < 0$, and the first-order return effect $\nabla J^\top\mathbb{E}[\widehat \vp_{\mathrm{PDA}} - \widehat \vp_{\mathrm{avg}}]$ is positive at every $N>1$ and $B$ tested (\cref{app:bias-variance-return}).
    \item The correction relies on Poissonization. With fixed-size batches, the same effect is much smaller.
\end{itemize}

\end{document}